%% file: 00-main.tex
\documentclass{article} 
\usepackage{iclr2027_conference,times}

\input{math_commands.tex}

\usepackage{hyperref}
\usepackage{url}
\usepackage{float}
\usepackage{graphicx}
\usepackage{textcomp}
\usepackage{xcolor}
\usepackage{algorithmic}
\usepackage[linesnumbered,ruled,vlined]{algorithm2e}
\usepackage{comment}
\usepackage{blindtext}
\usepackage{siunitx}
\usepackage{subcaption}
\usepackage{balance}
\usepackage{bm}
\usepackage{multirow}
\usepackage{booktabs}
\usepackage{threeparttable}
\usepackage[T1]{fontenc}
\usepackage{fix-cm}
\usepackage{makecell}
\usepackage{tabularx}
\hypersetup{hidelinks}
\usepackage{enumitem}

\newcommand{\solution}{\textit{CTGTrace}}

\title{Beyond Trajectory Imitation: Behaviorally Aligned Synthetic Mobility Generation}

\newcommand{\ANDcenter}{\end{tabular}\hfil\linebreak[4]\null\hfil
  \begin{tabular}[t]{l}\bf\rule{0pt}{24pt}\ignorespaces}
  
\author{Nirhoshan Sivaroopan 
\thanks{First Author's email address is sivaroopan.nirhoshan@sydney.edu.au} \\
University of Sydney\\
Australia \\
\And
Kanchana Thilakarathna \\
University of Sydney \\
Australia \\
\And
Chamara Madarasingha \\
Curtin University \\
Australia \\
\ANDcenter
Nadjib Achir \\
Inria \\
France \\
\And
Aline C. Viana \\
Inria \\
France \\
}

\usepackage{mdframed}
\usepackage{xcolor}
\usepackage{ulem}
\usepackage{microtype}

\newmdenv[
    backgroundcolor=gray!12,
    linecolor=gray!12,
    roundcorner=2pt,
    skipabove=6pt,
    skipbelow=6pt,
    innerleftmargin=6pt,
    innerrightmargin=6pt,
    innertopmargin=4pt,
    innerbottommargin=4pt,
]{findingbox}

\iclrfinalcopy 
\begin{document}

\maketitle

\begin{abstract}
\input{Files/Abstract}
\end{abstract}

\input{Files/Introduction-v3}
\input{Files/Methodology-v3}
\input{Files/Results-v6}

\input{Files/Conclusion}

\input{Files/Acknowledgements}

\input{Files/Statements}

\bibliography{99-base}
\bibliographystyle{iclr2027_conference}

\appendix
\input{Files/Appendix-v5}

\end{document}

%% file: math_commands.tex
\usepackage{amsmath,amsfonts,bm}

\def\eqref#1{equation~\ref{#1}}

\def\1{\bm{1}}

\DeclareMathAlphabet{\mathsfit}{\encodingdefault}{\sfdefault}{m}{sl}
\SetMathAlphabet{\mathsfit}{bold}{\encodingdefault}{\sfdefault}{bx}{n}



%% file: Files/Abstract.tex
Existing synthetic mobility generators primarily optimize day-level trajectory realism, but realistic trajectories can still misrepresent how an individual moves. We study this missing objective as behaviorally aligned synthetic mobility generation: generating trajectories that realize an explicit multi-scale behavioral specification. We introduce \solution{}, which represents individuals through 19 persistent characteristics and 16 daily intentions and realizes them through structured spatial generation, multi-day planning, and closed-loop trajectory decoding. Across five heterogeneous mobility populations, \solution{} achieves a mean normalized request-realization error of $0.175$ with correlation $r=0.925$, and we compare its synthetic populations with those of eleven published generators.  We further show that the framework supports partial specifications, scenario transfer, and generation without an underlying real individual, and release the resulting synthetic dataset and code.

%% file: Files/Introduction-v3.tex
\section{Introduction}
\label{sec:introduction}

Human mobility data supports a wide range of applications, including transportation planning, urban analytics, epidemic modelling, mobility prediction, and location-based services~\cite{gonzalez2008understanding,song2010limits,yabe2024yjmob}. However, obtaining large-scale, longitudinal mobility trajectories remains difficult. Direct collection requires sustained sensing and substantial processing, while many large-scale sources, such as mobile-network and application-derived traces, are owned by private providers and are available only commercially or under restricted access~\cite{mahajan2022data,yabe2024open}. Privacy concerns further constrain the sharing of fine-grained individual trajectories~\cite{demontjoye2013unique}. Synthetic mobility generation offers an alternative by producing artificial trajectories that preserve useful properties of real mobility without requiring the direct release of observed individual traces~\cite{zhu2023difftraj,deng2025mirage,ma2026pategail}.

Recent work has advanced synthetic mobility generation along several complementary directions. Early neural approaches such as MoveSim use adversarial sequence models to reproduce observed mobility transitions while incorporating urban spatial structure, while PateGAIL and PateGAIL++ formulate trajectory synthesis as imitation learning with privacy- and utility-aware training~\cite{feng2020movesim,wang2023pategail,ma2026pategail}. MBP-GAIL further conditions generation on discrete moving-behavior labels obtained by clustering POI-context transition patterns~\cite{lin2023mbpgail}, whereas MIRAGE combines a neural temporal point process with exploration and preferential-return dynamics~\cite{deng2025mirage}. Diffusion-based methods instead model trajectory distributions directly, with extensions for road topology and trip attributes, user-profile conditioning, or collaborative mobility structure~\cite{zhu2023difftraj,zhu2024controltraj,song2025profile,zhang2025noise}. Marionette broadens conditional generation to global and time-local contexts such as calendar, weather, and events~\cite{deng2025marionette}. More recently, LLM-based approaches model personal mobility through semantic activity reasoning and mobility intentions: LLMob uses LLM agents to infer individual activity patterns and motivations, CoPB reasons over planned-behavior factors to generate subsequent activities, and ELLMob reconciles habitual mobility with event-driven constraints~\cite{wang2024llmob,shao2026copb,wang2026ellmob}. These methods substantially improve trajectory realism and conditional generation, but their controls are primarily trip attributes, profile/context variables, discrete behavior classes, or inferred intentions rather than an explicit multi-scale specification whose realization is evaluated for each generated individual.

\begin{figure}
  \includegraphics[width=\linewidth]{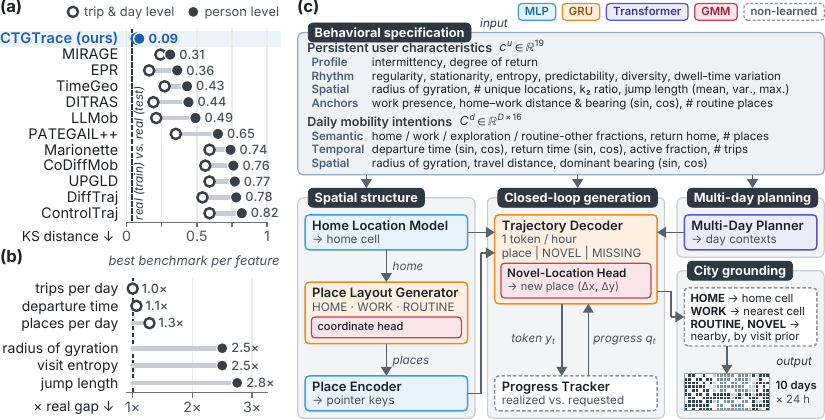}
   \vspace{-6mm}
  \caption{\textbf{Motivation and overview of \solution{}.}
(a) distance to real data for trip- and day-level statistics ($\circ$) and person-level characteristics ($\bullet$), averaged over five populations.
(b) Best benchmark on each feature, relative to the real (train) vs.\ real (test) gap (dashed).
(c) Overview of \solution{}.}
  \vspace{-8mm}
  \label{fig:architecture}
\end{figure}

\textbf{Limitation of existing approaches.}
Despite this progress, existing methods largely treat synthetic mobility as trajectory imitation, possibly conditioned on trip attributes, contexts, or constraints. This overlooks that individuals differ systematically in how they move: how much they explore or return, how regular and predictable they are, and how far they range~\cite{gonzalez2008understanding,pappalardo2015returners,alessandretti2018conserved,teixeira2021routine,amichi2023revealing,esper2024beauty,felix2026tracing,felix2026hexpose}; exploration--return dynamics alone separate Routiners (few places, long returns), Regulars, and Scouters (many places, long explorations) ~\cite{amichi2023revealing}. These differences are largely hidden in trip- and day-level statistics, which generators are usually evaluated on and reproduce comparatively well (Fig.~\ref{fig:architecture}(a)). Measured per person on 15 characteristics (leaving out work anchor-related characteristics), every published generator moves further from real data; even the closest lies at a KS distance of \(0.31\), against \(0.04\) between real training and test data. Even the best benchmark on each feature reproduces trips and places per day almost like real data, but remains \(2.5\)--\(2.8\times\) further from real on person level mobility features like radius of gyration, visit entropy, and jump length (Fig.~\ref{fig:architecture}(b)). Realistic trajectories and statistics therefore do not ensure realistic individuals.

\textbf{Positioning.} 
We characterize mobility behavior not by the specific locations and times in a trajectory, but through mobility metrics that capture \emph{how} an individual moves, such as exploration--return tendency, regularity, and spatial range. We argue that synthetic mobility should therefore be behaviorally aligned: the mobility exhibited by a generated individual should be consistent with an explicit description of that individual's intended behavior. We formulate this description at two complementary scales. Persistent user characteristics describe behavior across the observation window, including exploration--return tendencies, mobility rhythm, spatial extent, and recurrent anchors, while daily mobility intentions specify how that behavior unfolds on individual days through activity allocation, departure and return structure, mobility extent, and travel patterns. Together, they form a multi-scale behavioral specification of 19 persistent characteristics and 16 daily intentions, grounded in established mobility-analysis literature~\cite{felix2026hexpose,amichi2023revealing,felix2026tracing}. Realizing such mobility behavioural specifications in generated trajectories is challenging because its properties emerge at different scales or aspects: recurrent anchors define persistent spatial structure, daily intentions govern individual days, and behaviors such as exploration, preferential return, regularity, and diversity emerge only over the trajectory as a whole. A generator must therefore coordinate decisions across temporal and spatial dimensions while preserving these mobility behaviors when mapping generated trajectories onto a real city.

\textbf{Contributions.} To address these challenges, we introduce \solution{}, a structured generative framework for behaviorally aligned synthetic human mobility. Rather than asking a single sequence model to realize every behavioral property implicitly, \solution{} decomposes generation into home selection, recurrent-place generation, multi-day planning, causal trajectory realization, and city grounding, and it tracks behavioral progress during generation, so that properties at different scales are realized together rather than left to local next-step predictions.
Our contributions are:
\begin{itemize}[leftmargin=1.2em,itemsep=1pt,topsep=2pt,parsep=0pt,partopsep=0pt]
    \item \textbf{Behaviorally aligned synthetic mobility generation.}
    We formulate mobility generation around an explicit multi-scale description of how an individual is intended to behave, combining persistent user characteristics with daily mobility intentions. We realize this formulation through \solution{}, which coordinates spatial structure, multi-day planning, and closed-loop trajectory generation (Sections~\ref{sec:preliminaries} and~\ref{sec:method}).

    \item \textbf{Flexible multi-scale behavioral specification.}
    \solution{} flexibly accepts persistent, partial, or complete behavioral specifications, optionally combined with known spatial evidence, and generates complete trajectories while inferring unspecified behavioral aspects (Sections~\ref{sec:individual_alignment} and~\ref{sec:robustness_results}). It can also synthesize complete individuals without behavioral controls from an existing real person (Section~\ref{sec:population_quality}).

    \item \textbf{Comprehensive evaluation of synthetic mobility generation.}
    We evaluate generation at two complementary levels on five heterogeneous mobility populations. At the individual level, \solution{} realizes requested behavior with a mean error of $0.175$ training SDs ($r=0.925$) and reproduces seven never-requested traits more closely than the most similar real person (Section~\ref{sec:individual_alignment}). At the population level, it is closer to real data than all eleven published generators we compare with: its Feature KS is $2.05\times$ the real-versus-real level, against $6.59\times$ for the best of them, MIRAGE, and it also leads on sequence realism and downstream utility (Section~\ref{sec:population_quality}).

    \item \textbf{Synthetic mobility dataset and tool release.} 1.16 million de-novo synthetic people across five city populations, ten days each at one-hour resolution, in three mobility profiles: Routiner, Regular and Scouter (Section~\ref{sec:release}; Appendix~\ref{app:release}). For another temporal resolution or observation duration, trajectories can be regenerated by retraining \solution{} on the public populations with the released code. Both code and synthetic data are available here\footnote{\url{https://anonymous.4open.science/r/CTGTrace-482E}}.
\end{itemize}

%% file: Files/Methodology-v3.tex
\vspace{-2mm}
\section{Preliminaries and Overview}
\label{sec:preliminaries}
\vspace{-2mm}
\solution{} learns from the trajectories of real people in one city and generates synthetic people for that city, with two goals: each generated person should move as a behavioral request describes, and the generated population should preserve the properties of real mobility in that city. We represent the mobility of an individual user $u$ over $D$ days and $H$ time intervals per day as
\begin{equation}
    \mathbf{X}_{u}
    =
    (x_{u,1},\ldots,x_{u,T}),
    \qquad T=DH,
\end{equation}
where $x_{u,t}$ denotes a location in the map of the target city, or a missing observation. In the main setting, observation window $D=10$ and $H=24$, yielding $T=240$ hourly records per individual.

\textbf{Behavioral specification -}
In this work, we capture behavior in mobility through the set of characteristics extracted from $\mathbf{X}_{u}$, as detailed in Appendix~\ref{app:method_details}.
We describe the intended individual user behavior at two complementary levels. \textit{Persistent user characteristics} $\mathbf{c}^{u}\in\mathbb{R}^{19}$ describe behavior across the complete observation window, whereas \textit{daily mobility intentions} $\mathbf{C}^{d}\in\mathbb{R}^{D\times16}$ describe how mobility is intended to unfold on individual days. A binary mask $\mathbf{M}^{d}\in\{0,1\}^{D\times16}$ indicates which daily intentions are supplied, giving
\begin{equation}
    \mathcal{B}
    =
    \left(
        \mathbf{c}^{u},
        \mathbf{C}^{d},
        \mathbf{M}^{d}
    \right)
    \label{eq:behavior_request}
\end{equation}
This specification spans the behavioral groups summarized in Fig.~\ref{fig:architecture}(c); the complete 35 dimensions and their definitions are provided in Appendix~\ref{app:behavioral_details}. The dimensions describe complementary aspects of mobility behavior rather than statistically independent or causally complete variables. We further categorize individuals as \textit{Routiners}, \textit{Regulars}, or \textit{Scouters} based on exploration--return preferences~\cite{amichi2023revealing,felix2026tracing}: Routiners repeatedly visit a small set of familiar places, Scouters explore more new locations, and Regulars lie between these extremes.


\textbf{Behavior versus spatial evidence -}
The behavioral specification describes how the individual is intended to move; optional spatial evidence instead identifies known recurrent places for that individual. These inputs are independent: daily intentions and spatial evidence can each be complete, partial, or absent.

\textbf{Overview of \solution{} -}
Fig.~\ref{fig:architecture}(c) summarizes \solution{}. It is trained on the real trajectories of one city, without a road network or points of interest: the cells observed in these trajectories form its map. Besides the neural components, training estimates the city-level quantities used in generation: normalization statistics, a pool of candidate home cells, a destination-attractiveness prior that counts visits per cell, and the cell vocabulary. The generation input is a request $\mathcal{B}$, taken from a real person (Section~\ref{sec:individual_alignment}) or sampled de novo from a Gaussian copula fitted to the training people's persistent characteristics, which keeps their marginals and dependence while describing no real individual, as in Sections~\ref{sec:population_quality} and~\ref{sec:release}. A Home Location Model selects the home and a Place Layout Generator lays out the recurrent places (Section~\ref{sec:spatial_structure}); a Multi-Day Planner turns the request into day contexts, and a Trajectory Decoder emits one location per hour while a Progress Tracker reports how much of the request has been realized (Section~\ref{sec:closed_loop_generation}); city grounding maps each place to a city cell (Section~\ref{sec:grounding_training}). The output has the format of the training data: for each synthetic person, a $D\times H$ sequence of cells or missing hours with semantic states.

\section{Methodology}
\label{sec:method}

This section details the stages of the overview in Section~\ref{sec:preliminaries}, following Fig.~\ref{fig:architecture}(c): the persistent spatial structure, behavioral planning and closed-loop generation, and city grounding with model training.
\subsection{Constructing the Persistent Spatial Structure}
\label{sec:spatial_structure}

\textbf{Home selection -}
Home is selected before both spatial-layout and temporal generation, because residential context shapes both where recurrent destinations lie and how they are used over time. A separately trained Home Location Model scores plausible residential cells conditioned on the persistent user characteristics. The selected home is then provided independently to both the Place Layout Generator and the Trajectory Decoder; if home is supplied as spatial evidence, the observed location is retained instead.

\textbf{Place layout generator -}
Human mobility typically alternates between repeated visits to a small repertoire of familiar locations and less frequent exploration. We therefore generate recurrent and novel places separately. The recurrent scaffold contains HOME, available WORK anchors, and remaining ROUTINE places; each place has a home-relative coordinate, expected visit count, and semantic role. One-off destinations are generated later when the trajectory decoder chooses to explore.

A key design choice is to separate the stochastic shape of this recurrent-place configuration from geometry already specified by the intended behavior. For example, home--work bearing determines orientation, while mobility range largely determines scale of movement. Rather than asking a neural model to relearn these transformations, the Place Layout Generator learns a canonical home-relative configuration and the requested frame is imposed explicitly:
\begin{equation}
    \mathbf{l}_{p}
    =
    s_u\,\mathbf{R}(\theta_u)\,\hat{\mathbf{l}}_{p},
    \label{eq:similarity_transform}
\end{equation}
where $\hat{\mathbf{l}}_{p}$ is a generated canonical location, $\mathbf{R}(\theta_u)$ applies the intended orientation, and $s_u$ restores the intended spatial scale. Discrete structural characteristics such as work presence and the number of routine places are likewise instantiated explicitly. When spatial evidence is available, known places remain fixed and only the missing structure is synthesized. The exact canonicalization and anchor-preserving scale adjustment are given in Appendix~\ref{app:spatial_scaffold}.

\subsection{Behavioral Planning and Closed-Loop Generation}
\label{sec:closed_loop_generation}

\textbf{From global characteristics to trackable targets -}
Several persistent characteristics cannot be attached to a single time slot. Exploration, return, regularity, stationarity, and repertoire size describe statistics of the trajectory accumulated over time. Static conditioning alone therefore gives an autoregressive decoder no indication of whether it is currently under- or over-realizing these characteristics. Before decoding, \solution{} converts compatible persistent characteristics into compact trajectory-level behavioral targets, such as the intended number of observed events and distinct places, exploration--return structure, and repeated occupancy. These are deterministic consequences of the behavioral specification rather than predictions of another neural network. The Multi-Day Planner, implemented as a 4-layer Transformer, combines these targets with the persistent characteristics, available daily intentions, their masks, and temporal context to produce one representation for each day.
Unspecified daily intentions are not imputed before generation; they remain free for the trajectory decoder to realize.

\textbf{Causal trajectory realization -}
A 3-layer GRU generates a single causal sequence across all $240$ hours. At each hour it emits one of the recurrent-place identities, \textsc{NOVEL}, or \textsc{MISSING}. Recurrent places are represented by MLP-derived keys and selected through pointer-style scoring, allowing place desirability to depend on visitation history without changing place identity. When \textsc{NOVEL} is selected, an 8-component Gaussian-mixture head proposes a new home-relative destination.

The central mechanism is a feedback loop between the generated trajectory and the behavioral specification. After every decision, a deterministic Progress Tracker updates causal statistics of the trajectory prefix---including observations, distinct places, exploration and return behavior, runs, and dwell structure---and computes what remains to be realized for the targeted quantities (dwell length is tracked as state only). For example, the remaining exploration demand is represented as
\begin{equation}
    q^{E}_{t}
    =
    \frac{E^\star-E_t}
         {\max(1,N^\star-N_t)},
    \label{eq:exploration_deficit}
\end{equation}
where $E^\star$ and $N^\star$ are the target numbers of explorations and observations, while $E_t$ and $N_t$ denote what the current trajectory prefix has already produced. Analogous residual signals are maintained for the remaining trajectory-level and supplied daily characteristics. Thus, generation operates as:

   \begin{findingbox}
   \centering
   \text{trajectory prefix}
    $\rightarrow$
    \text{behavioral progress}
    $\rightarrow$
    \text{remaining demand}
    $\rightarrow$
    \text{next decision}
    \end{findingbox}
%
%
This feedback is what allows trajectory-level characteristics to influence local decisions throughout generation instead of appearing only as static conditioning variables. Semantic states follow from the generated places by construction (HOME and WORK from the selected anchor, EXPLORE at the first visit to a non-seeded place, OTHER-ROUTINE otherwise), so no separate state head can contradict the location sequence.

\subsection{City Grounding and Model Training}
\label{sec:grounding_training}

\textbf{City-aware grounding -}
The generator operates over abstract place identities and home-relative coordinates, whereas its output must occupy real cells of the target city. We therefore separate which behavioral place is visited from which physical city cell realizes that place. Home is grounded first, followed by work anchors so that the intended anchor geometry is preserved. For routine and novel places, nearest-cell projection alone is insufficient: nearby urban cells can have very different visitation frequencies. Grounding therefore balances geometric proximity with an empirical destination-attractiveness prior estimated from the training population,
\begin{equation}
    p(c\mid\mathbf{q})
    \propto
    \exp
    \left[
        \lambda\log P_{\mathrm{visit}}(c)
        -
        \frac{d(\mathbf{q},c)}{\tau}
    \right],
    \label{eq:destination_grounding}
\end{equation}
where $\mathbf{q}$ is the generated coordinate. This preserves the intended geometry while avoiding unrealistic use of the city's spatial support.

\textbf{Training -}
The Home Location Model is trained separately with a contrastive ranking objective. The remaining neural components are optimized jointly using
\begin{equation}
\begin{split}
    \mathcal{L}
    =\;&
    \mathcal{L}_{\mathrm{token}}
    +
    \mathcal{L}_{\mathrm{exist}}
    +
    0.15\,\mathcal{L}_{\mathrm{novel}}
    +
    0.15\,\mathcal{L}_{\mathrm{layout}}
    +
    0.15\,\mathcal{L}_{\mathrm{count}}
    +
    0.05\,\mathcal{L}_{\mathrm{plan}},
    \label{eq:generator_loss}
\end{split}
\end{equation}
where $\mathcal{L}_{\mathrm{token}}$ is cross-entropy over hourly location tokens, $\mathcal{L}_{\mathrm{exist}}$ is binary cross-entropy for recurrent-place existence, $\mathcal{L}_{\mathrm{novel}}$ and $\mathcal{L}_{\mathrm{layout}}$ are Gaussian-mixture negative log-likelihoods for novel and recurrent-place coordinates, $\mathcal{L}_{\mathrm{count}}$ supervises recurrent-place visitation counts, and $\mathcal{L}_{\mathrm{plan}}$ is an auxiliary objective over masked daily intentions. During training, daily intentions are masked under multiple patterns so that one checkpoint supports complete, partial, and persistent-only specifications. Full optimization and implementation details are given in Appendix~\ref{app:method_details}.

%% file: Files/Results-v6.tex
\vspace{-2mm}
\section{Experimental Setup}
\label{sec:experiments}
\vspace{-2mm}
\textbf{Datasets.}
We evaluate on five mobility populations chosen to expose complementary sources of variation. Shanghai is a non-public, pseudonymized telecom-derived mobility dataset covering ten days, while Shenzhen is a public anonymized cellular dataset~\cite{zhang2015urbancps}; together they provide geographic variation across two Chinese cities with substantially different observation densities. YJMob-A and YJMob-B are different cohorts from the same Japanese metropolitan region under business-as-usual mobility, while YJMob-B and YJMob-C use the same source cohort under business-as-usual and emergency conditions, respectively~\cite{yabe2024yjmob}. All main experiments use a common representation of ten days with 24 hourly slots per day, with person-disjoint training, validation, and test splits. Dataset construction, population sizes, spatial resolutions, missingness, and preprocessing are detailed in Appendix~\ref{app:data}.

\textbf{Generation settings.}
Our primary behavioral-alignment setting supplies the 19 persistent user characteristics, but no daily mobility intentions and no real place evidence. We additionally consider a \textit{full} setting in which all daily intentions are supplied, and a \textit{de-novo} setting in which no real individual provides the request.

\textbf{Baselines.}
We compare with eleven published trajectory generators spanning neural event models, diffusion, imitation learning, LLM agents, and classical mechanistic mobility models: MIRAGE~\cite{deng2025mirage}, Marionette~\cite{deng2025marionette}, PATEGAIL++~\cite{ma2026pategail}, DiffTraj~\cite{zhu2023difftraj}, ControlTraj~\cite{zhu2024controltraj}, UPGLD~\cite{song2025profile}, CoDiffMob~\cite{zhang2025noise}, LLMob~\cite{wang2024llmob}, DITRAS~\cite{pappalardo2018ditras}, TimeGeo~\cite{jiang2016timegeo}, and EPR~\cite{song2010epr} (Table~\ref{tab:benchmark_methods}). Each method is ported to the same $10\times24$ city-cell representation and evaluated with the same metric implementation on the same five populations. The common cross-method benchmark uses $n=1{,}000$ generated individuals per population. MIRAGE, DITRAS, TimeGeo, and EPR are the primary comparisons, because their native outputs already describe repeated individual places over time; the other seven require stronger representation transfer and serve as field-coverage references. Scored on their native outputs instead of the hourly grid, the primary comparisons' person-level gap of Fig.~\ref{fig:architecture}(a) changes by at most $0.03$, less than the $0.037$ separating two real samples. Reproduction details, all adaptations, and these checks are in Appendix~\ref{app:benchmark_protocol}.

\textbf{Evaluation protocol.}
We distinguish paired evaluation, which asks whether a generated individual realizes a supplied behavioral specification, from unpaired evaluation, which asks whether a generated population preserves properties of real mobility and therefore applies to every generator. Distributional and realism scores are calibrated against matched real-versus-real references wherever appropriate. For utility, every downstream model is tested exclusively on the real test set and compared with the same model trained on a size-matched real corpus. Metric definitions, null construction, and downstream task details are provided in Appendix~\ref{app:evaluation_protocol}.

\section{Results}
\label{sec:results}

We first test whether each generated person realizes the behavior requested for them (Section~\ref{sec:individual_alignment}), on the 35 requested characteristics (Table~\ref{tab:rq1_main}) and on seven held-out traits that are never requested (Table~\ref{tab:heldout_traits}); there, every person is generated from the request of a held-out real person. Section~\ref{sec:population_quality} then compares de-novo populations, whose persistent characteristics are sampled and correspond to no real person, with real data and eleven published generators (Table~\ref{tab:benchmark_mega}), covering behavioral and spatial fidelity, sequence realism, downstream utility, diversity and non-imitation, and privacy. Section~\ref{sec:ablation_results} isolates the contribution of each component, Section~\ref{sec:robustness_results} tests robustness beyond the main setting, and Section~\ref{sec:release} evaluates the released dataset. 
Feature KS, Realism and the held-out-trait scores are divided by the real-versus-real level ($\times$null); Dist. JS and the spatial JSDs are reported raw, next to their real-versus-real values.

\vspace{-2mm}
\subsection{Individual-Level Behavioral Realization}
\label{sec:individual_alignment}
\vspace{-2mm}

Table~\ref{tab:rq1_main} summarizes the results. The 19 persistent characteristics are evaluated under persistent-only generation, while the 16 daily intentions are evaluated when explicitly supplied; their merged score therefore evaluates each quantity only when requested. MAE is normalized by the training-population standard deviation. 
For further analysis, we group factors by how the request influences generation: analytically imposed (A), where the request directly determines generated structure; closed-loop targeted (C), where realization is explicitly tracked during decoding; and emergent/learned (E), where the request conditions the generator without an explicit realization rule.

\begin{table*}[t]
\centering
\tiny
\setlength{\tabcolsep}{3.3pt}
\caption{\textbf{Individual-level behavioral realization.} The first block separates persistent and daily realization. The mechanism block reports MAE$/r$ for analytically imposed (A), closed-loop targeted (C), and emergent/learned (E) factors. Profile agreement summarizes the exploration--return profile. The final block compares \solution{} with requester-specific optimized EPR on the four requested quantities expressible by EPR; EPR-4 is its raw variant, while the mask-matched variant reaches $0.396$ on average (Table~\ref{tab:request_epr_release}). All-35 values are mean$\pm$SD over five generation draws.}
\vspace{-4mm}
\label{tab:rq1_main}
\begin{tabular}{l rrrr rrr rr r}
\toprule
& \multicolumn{3}{c}{\textbf{Multi-scale realization}} & \multicolumn{3}{c}{\textbf{Realization mechanism}} & \multicolumn{2}{c}{\textbf{Profile}} & \multicolumn{2}{c}{\textbf{Matched Request-EPR}} \\
\cmidrule(lr){2-4}\cmidrule(lr){5-7}\cmidrule(lr){8-9}\cmidrule(lr){10-11}
Population & Pers.-19 $\downarrow$ & Daily-16 $\downarrow$ & All-35 $\downarrow$  & A: MAE/$r$ & C: MAE/$r$ & E: MAE/$r$ & Acc. $\uparrow$ & $\kappa$ $\uparrow$ & Ours-4 $\downarrow$ & EPR-4 $\downarrow$ \\
\midrule
Shanghai & .155 & .077 & .119$\pm$.003  & .183/.921 & .082/.975 & .119/.959 & .949 & .912 & .101 & .444 \\
Shenzhen & .186 & .140 & .165$\pm$.001  & .196/.905 & .124/.964 & .177/.925 & .921 & .865 & .138 & .479 \\
YJMob-A & .233 & .124 & .183$\pm$.002  & .295/.852 & .137/.951 & .172/.924 & .935 & .889 & .167 & .505 \\
YJMob-B & .265 & .133 & .205$\pm$.002  & .350/.827 & .153/.941 & .186/.917 & .917 & .859 & .177 & .488 \\
YJMob-C & .260 & .133 & .202$\pm$.002  & .357/.814 & .147/.946 & .182/.917 & .928 & .882 & .169 & .486 \\
\midrule
\textbf{Mean} & .220 & .121 & \textbf{.175}  & .276/.864 & \textbf{.129/.955} & .167/.929 & \textbf{.930} & \textbf{.881} & \textbf{.150} & .480 \\
\bottomrule
\end{tabular}
\vspace{-4mm}
\end{table*}

\textbf{\solution{} realizes requested behavior at both scales.}
Generated behavior tracks the request across all 35 dimensions (mean per-factor $r=0.925$) with a mean error of $0.175$ SD, under a fifth of the between-person spread. Daily intentions average $0.121$ SD, and even the more difficult persistent characteristics, which must emerge over ten days from the request alone, average $0.220$ SD.

\textbf{Alignment is not an artifact of imposed structure.}
The six imposed dimensions are the hardest to realize, since imposed structure must survive decoding and city grounding. Emergent dimensions, which no rule targets, come close to closed-loop ones, and even the seven with neither imposed structure nor residual-demand control match the closed-loop average ($0.128$ vs.\ $0.129$ SD; Appendix~\ref{app:alignment}).

\textbf{\solution{} preserves requested exploration--return profiles.}
The profile (Routiner, Regular, or Scouter) is recovered for over $91\%$ of individuals (Cohen's $\kappa>0.85$), as both defining quantities are realized closely (MAE/$r$ of $0.075$/$0.964$ for intermittency and $0.122$/$0.983$ for degree of return).

\textbf{\solution{} follows requests far more closely than request-calibrated EPR.}
As most generators lack a request interface, we optimize EPR's five person-specific parameters from each request and score a fresh trajectory on the four quantities EPR can express. Even with this per-person calibration, EPR's error is $2.8$--$4.4\times$ that of \solution{} in every population, and its mask-matched variant's is still $2.6\times$ on average. Since both receive the same request, the advantage comes from how \solution{} realizes it, not from extra information (Appendix~\ref{app:request_epr}).

\textbf{Structured generation, not conditioning alone, drives realization.}
A flat conditional Transformer (FCT) with the same inputs, predicting cells directly without the recurrent-place scaffold, Multi-Day Planner, pointer mechanism, Progress Tracker, or city grounding, has $3.0$--$10.6\times$ \solution{}'s persistent-request MAE on Shanghai, Shenzhen, and YJMob-B. Adding \solution{}'s progress representation closes only $22$--$48\%$ of this gap, so its other stages supply most of the gain (Appendix~\ref{app:flat_baseline}).

\textbf{Requested behavior carries over to traits that are never requested.}
To test alignment beyond the 35 characteristics, we fixed in code, before computing any of them, seven established mobility traits that are not among the 35 and cannot be computed from the 19 persistent characteristics supplied here~\cite{gonzalez2008understanding,song2010epr,goh2008burstiness,schneider2013motifs}. Given only a requester's 19 persistent characteristics, \solution{} matches the requester's own value more closely than the real person with the most similar 19 characteristics does on all seven traits, more closely than request-calibrated EPR on all seven, and more closely than the population mean on six (Table~\ref{tab:heldout_traits}; Appendix~\ref{app:heldout_traits}). The exception, the weekday--weekend contrast, is not determined by the 19 characteristics for real people either (nearest real person: $r=0.06$). At population level, the de-novo release is $2.11\times$ the real-versus-real floor on these traits, against $4.91\times$ for MIRAGE and $8.0$--$9.2\times$ for the mechanistic references (Table~\ref{tab:heldout_population}).

\begin{table}[t]
\centering
\tiny
\setlength{\tabcolsep}{4pt}
\caption{\textbf{Held-out traits}, fixed  before any was computed; none is among the 35 characteristics or computable from the 19 that the generator receives here. MAE in training SDs between each persistent-only generated person and its requester, next to three references: the population mean, the real person nearest in the 19 characteristics, and request-calibrated EPR (better of raw and mask-matched). Motifs: mean per-pair JS divergence. Five-population means.}
\vspace{-4mm}
\label{tab:heldout_traits}
\begin{tabular}{lcccc}
\toprule
Trait & Pop.\ mean & Nearest real & Req.-EPR & \solution{} \\
\midrule
24-hour return rate & .79 & .50 & 1.70 & \textbf{.47} \\
Day-to-day similarity & .81 & .32 & .68 & \textbf{.24} \\
Weekday--weekend contrast & \textbf{.57} & .76 & .80 & .67 \\
Exploration growth exponent & .80 & .62 & .77 & \textbf{.59} \\
Visitation Zipf exponent & .78 & .27 & .57 & \textbf{.14} \\
Trip-timing burstiness & .78 & .76 & 1.06 & \textbf{.65} \\
Daily motif profile & .46 & .43 & .47 & \textbf{.40} \\
\bottomrule
\end{tabular}
\vspace{-4mm}
\end{table}

\vspace{-2mm}
\subsection{Population-Level Synthetic Mobility Quality}
\label{sec:population_quality}
\vspace{-2mm}

Having established paired behavioral realization, we next evaluate whether the resulting synthetic population preserves the broader properties required of useful mobility data. Table~\ref{tab:benchmark_mega} compares \solution{} with eleven published generators across complementary population-level axes, averaged over five populations. The \solution{} row uses de-novo people sampled from the copula (Section~\ref{sec:preliminaries}), so no real individual underlies any of its trajectories.

\begin{figure}
\includegraphics[width=\linewidth]{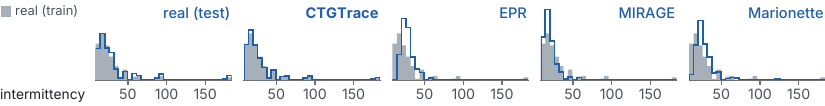}
\vspace{-6mm}
\caption{Intermittency distributions of synthetic populations compared with the real test population.}
\vspace{-4mm}
\label{fig:intermittency}
\end{figure}

\emph{Population fidelity.} \textbf{\solution{} is by far the closest to real populations.}
Feature KS measures, for each behavioral characteristic, the largest gap between the synthetic and real cumulative distributions, normalized so that two real samples score about $1\times$. Over the 35 characteristics, \solution{} reaches $2.05\times$, against $6.59\times$ for the strongest baseline, MIRAGE, $9.40$--$10.92\times$ for the mechanistic references, and $9.78\times$ for the LLM agent LLMob (Fig.~\ref{fig:intermittency}; Appendix~\ref{app:factorlevelalignment}). The copula supplies only the 19 persistent characteristics, yet the 16 daily ones, produced by the generator alone, reach $1.90\times$; fed the identical copula draws, request-calibrated EPR reaches $8.23\times$, so the advantage does not come from the draws (Appendix~\ref{app:input_realized}). The person-level gap identified in the introduction thus largely closes, even though no real individual underlies these trajectories. Distribution JS, the mean Jensen--Shannon distance over thirteen conventional mobility distributions, agrees: \solution{} reaches $0.107$, close to the real--real $0.078$ and under half of MIRAGE's $0.249$, and the ranking holds under Hellinger, Wasserstein/IQR, and KS (Appendix~\ref{app:distribution_metrics}).

\emph{Sequence realism.} \textbf{\solution{} comes closest to real temporal structure.}
Realism averages ten diagnostics of properties the specification does not directly summarize (motifs, dwell times, semantic transitions, switching rates, circadian patterns), each normalized by real--real variability. \solution{} scores $1.42\times$ the real-data null, against $3.58\times$ for MIRAGE and $5.60$--$6.90\times$ for the mechanistic references, and given a request it reaches the real-data level ($0.93$--$0.99\times$ vs.\ $0.90\times$). A learned two-sample classifier separates the primary baselines from real data almost perfectly (AUC $0.993$) but \solution{} only weakly ($0.587$), and \solution{}'s speed tail is also the smallest (Appendix~\ref{app:realism}).

\emph{Spatial fidelity.} \textbf{\solution{} reproduces origin--destination flows most closely.}
Cell JSD compares where visits fall across city cells; OD JSD compares how trips spread over origin--destination cell pairs. \solution{} has the lowest OD JSD of all generators ($0.2012$ vs.\ $0.1724$ between real samples), ahead of EPR, DITRAS, and TimeGeo, which are built around aggregate destination laws. Its cell JSD matches the real--real reference ($0.3075$ vs.\ $0.3055$), with MIRAGE slightly lower, and it best preserves the ranked popularity of places, staying competitive on other spatial views (Appendix~\ref{app:spatial_fidelity}).

\emph{Independent utility.} \textbf{Models trained on \solution{} nearly match models trained on real data.}
Each model is trained on the release and tested on real data, on targets outside the specification. For next-visit prediction, Acc@1 is the share of real visits whose top prediction is correct: \solution{} reaches $0.542$, against $0.548$ with real training and $0.515$ for MIRAGE. For $256$-zone occupancy nowcasting, $R^2$ is the share of variance in real zone populations explained: \solution{} and MIRAGE tie at $0.91$ (real: $0.929$), while all others stay below $0.80$. For an SIR epidemic calibrated on real mobility, MAPE is the relative error between curves simulated on synthetic and real co-location: \solution{} is lowest among generators ($21.1\%$ vs.\ $24.4\%$ for MIRAGE, $57.9\%$ for LLMob, and over $110\%$ for the rest), though large real--real variation makes this a stress test, not a fine-grained ranking (Appendix~\ref{app:utility}).

\emph{Behavior preservation.} \textbf{Behavioral structure remains learnable from the release.}
Models trained on \solution{} nearly match real training at predicting a person's mobility profile from the first three days (Prefix F1 $0.696$ vs.\ $0.715$) and at recommending their secondary places (NDCG@3 $0.895$ vs.\ $0.900$); they slightly exceed it on activity-state prediction (Act.\ F1 $0.450$ vs.\ $0.441$) and lead every other generator on all three. As these targets overlap the specification, they measure preserved behavioral structure, not independent utility.

\emph{Diversity and non-imitation.} \textbf{\solution{} neither copies training individuals nor collapses.}
No generated trajectory is an exact ordered copy of a training trajectory, whereas the same detector flags $84$--$99\%$ of a retrieval control's copies of training data. Train similarity, the maximum Jaccard overlap between a person's visited cells and any training individual's, relative to held-out real people, is $0.86$: generated people are no closer to the training set than unseen real ones. Coverage, the distinct cells reached relative to an equal-size real population, is $0.89$. \solution{} is closest to $1$ on both, while some generators over-disperse (up to $1.30$) or collapse spatially (down to $0.01$; Appendix~\ref{app:diversity}).

\emph{Privacy.} \textbf{Fidelity comes without detectable membership leakage.}
Membership inference (MIA) tests whether an attacker can tell that a given real trajectory was used for training, with ROC-AUC $0.5$ at chance. The black-box DOMIAS attack~\cite{vanbreugel2023domias} reaches only $0.503$ on the fully synthetic release. Releases conditioned on real requesters also stay at chance ($0.503$--$0.504$ at $n=10{,}000$; Appendix~\ref{app:privacy}). This is an empirical audit against memorization, not a formal or checkpoint-level guarantee; differentially private training and stronger, mobility-specific attacks are beyond the scope of this work.

\begin{table*}[]
\centering
\setlength{\abovecaptionskip}{0pt}%
\setlength{\belowcaptionskip}{0pt}%
\caption{ \textbf{Population-level synthetic mobility evaluation across five populations.} Feature KS and Dist.\ JS measure behavioral and conventional distributional fidelity; Realism summarizes the independent sequence battery. Coverage and train similarity are calibrated against equal-size real references and are best near one; MIA is best near $0.5$. Generators are listed in two blocks: the four primary comparisons, then the seven transferred references, whose native outputs require stronger representation transfer (Appendix~\ref{app:benchmark_protocol}). }
\label{tab:benchmark_mega}
\vspace{2pt}
\tiny
\setlength{\tabcolsep}{1pt}
\setlength{\aboverulesep}{0.3ex}%
\setlength{\belowrulesep}{0.45ex}%
\renewcommand{\arraystretch}{0.9}%
\def\hstk#1{{\renewcommand{\arraystretch}{0.8}\begin{tabular}[b]{@{}c@{}}#1\end{tabular}}}%
\def\hd#1{\multicolumn{1}{c}{\hstk{#1}}}%
\newcolumntype{N}[1]{>{\setbox0\hbox{#1}\hbox to\wd0\bgroup\hss}c<{\egroup}}%
\begin{tabular*}{\textwidth}{@{\extracolsep{\fill}} l N{00.00}N{.000} N{0.00} N{.0000}N{.0000} N{.000}N{.000}N{000.0} N{.000}N{.000}N{.000} N{0.00}N{0.00} N{.000} @{}}
\toprule
& \multicolumn{2}{c}{\hstk{\textbf{Behavioral}\\\textbf{fidelity}}}
& \multicolumn{1}{c}{\hstk{\textbf{Seq.}\\\textbf{realism}}}
& \multicolumn{2}{c}{\hstk{\textbf{Spatial}\\\textbf{fidelity}}}
& \multicolumn{3}{c}{\hstk{\textbf{Independent}\\\textbf{utility}}}
& \multicolumn{3}{c}{\hstk{\textbf{Behavior}\\\textbf{preservation}}}
& \multicolumn{2}{c}{\hstk{\textbf{Diversity /}\\\textbf{non-imitation}}}
& \multicolumn{1}{c}{\hstk{\textbf{Leakage}\\\textbf{check}}} \\
\cmidrule(lr){2-3}\cmidrule(lr){4-4}\cmidrule(lr){5-6}\cmidrule(lr){7-9}\cmidrule(lr){10-12}\cmidrule(lr){13-14}\cmidrule(lr){15-15}
Method
& \hd{Feat.\\KS $\downarrow$} & \hd{Dist.\\JS $\downarrow$}
& \hd{Realism\\$\downarrow$}
& \hd{Cell\\JSD $\downarrow$} & \hd{OD\\JSD $\downarrow$}
& \hd{Next\\Acc. $\uparrow$} & \hd{Occ.\\$R^2$ $\uparrow$} & \hd{SIR\\MAPE $\downarrow$}
& \hd{Prefix\\F1 $\uparrow$} & \hd{Rec.\\NDCG $\uparrow$} & \hd{Act.\\F1 $\uparrow$}
& \hd{Cover.\\$\rightarrow1$} & \hd{Train\\sim. $\rightarrow1$}
& \hd{MIA\\$\rightarrow.5$} \\
\midrule
\textbf{Real reference} & \textit{1.00} & \textit{.078} & \textit{.90} & \textit{.3055} & \textit{.1724} & \textit{.548} & \textit{.929} & \textit{12.1} & \textit{.715} & \textit{.900} & \textit{.441} & \textit{1.00} & \textit{1.00} & \textit{$\approx$.50} \\
\textbf{\solution{}, de-novo} & \textbf{2.05} & \textbf{.107} & \textbf{1.42} & .3075 & \textbf{.2012} & \textbf{.542} & \textbf{.909} & \textbf{21.1} & \textbf{.696} & \textbf{.895} & \textbf{.450} & \textbf{.89} & \textbf{.86} & .503 \\
\midrule
MIRAGE [KDD'25]& 6.59 & .249 & 3.58 & \textbf{.2904} & .3969 & .515 & .908 & 24.4 & .542 & .810 & .375 & .81 & .61 & .502 \\
DITRAS [DMKD'18] & 10.92 & .377 & 5.60 & .3100 & .2378 & .363 & .794 & 221.8 & .196 & .736 & .207 & .75 & .73 & .504 \\
TimeGeo [PNAS'16] & 9.40 & .382 & 6.90 & .4359 & .3637 & .447 & .782 & 136.2 & .443 & .875 & .242 & 1.30 & .62 & .513 \\
EPR [Nat. Phy.'10] & 10.41 & .325 & 6.75 & .4121 & .2086 & .450 & .785 & 134.3 & .303 & .787 & .205 & 1.29 & .65 & .504 \\
\midrule
LLMob [NeurIPS'24] & 9.78 & .411 & 10.8 & .3397 & .2043 & .394 & .731 & 57.9 & .238 & .626 & .220 & .65 & 1.61 & .513 \\
PATEGAIL++ [ICLR'26] & 16.04 & .630 & 12.4 & .4253 & .3015 & .354 & .773 & 110.8 & .173 & .711 & .153 & 1.29 & .43 & .500 \\
DiffTraj [NeurIPS'23]& 17.48 & .664 & 10.9 & .9899 & .9616 & .388 & .502 & 709.4 & .206 & .772 & .162 & .11 & .29 & .488 \\
CoDiffMob [WWW'25] & 17.82 & .739 & 13.1 & .8398 & .8280 & .367 & .556 & 449.8 & .409 & .850 & .126 & .87 & .19 & .493 \\
Marionette [KDD'25] & 17.83 & .676 & 13.1 & .8725 & .8961 & .325 & .067 & 535.6 & .240 & .648 & .239 & .09 & .81 & .493 \\
UPGLD [TKDD'24] & 18.25 & .707 & 11.5 & .9923 & .9943 & .319 & $<0$ & 804.0 & .123 & .616 & .129 & .01 & .37 & .498 \\
ControlTraj [KDD'24] & 19.46 & .736 & 12.4 & .9932 & .9581 & .292 & .434 & 622.3 & .126 & .724 & .140 & .05 & .23 & .492 \\
\bottomrule
\end{tabular*}
\vspace{-2mm}
\end{table*}


\vspace{-2mm}
\subsection{Ablation Study}
\label{sec:ablation_results}
\vspace{-2mm}

The ablations reveal a clear hierarchy: recurrent-place usage contributes most to behavioral realization, trajectory-level progress adds a smaller consistent gain, and the spatial components refine the result.

\begin{table}[t]
\centering
\scriptsize
\caption{\textbf{Behavioral ablations.} Mean increase in released-grid MAE after removing or replacing each component; positive values are worse. Retrained interventions use three seeds per arm.}
\vspace{-4mm}
\label{tab:rq4_main}
\begin{tabular}{p{6cm}lc}
\toprule
Intervention & Populations & Mean $\Delta$MAE$_{\mathrm{SD}}$ $\uparrow$ \\
\midrule
Remove recurrent-place count supervision & SH/SZ/YJ-B & \textbf{+0.597} \\
Remove coordinate-mixture objective & SH/SZ/YJ-B & +0.020 \\
Remove trajectory progress information & SH/SZ/YJ-B & +0.117 \\
Canonical layout $\rightarrow$ direct layout & SZ/YJ-B & +0.009 \\
Remove daily context from layout & SZ/YJ-B & +0.008 \\
\bottomrule
\end{tabular}
\vspace{-6mm}
\end{table}

\textbf{Recurrent-place usage is the behavioral backbone. }
Removing visitation-count supervision increases behavioral error by $0.560$--$0.637$ SD across the three tested populations, far more than any other intervention. The checkpoints remain active, but generated trajectories no longer use recurrent places with the intended frequencies, showing that plausible recurrent locations alone are insufficient. Although the decoder's pointer keys use observed recurrent-place counts in training and the Place Layout Generator's predictions in generation, this asymmetry does not explain the result: removing the count channel or replacing the training input with place layout generator's own prediction increases combined behavioral error by $18$--$27\%$. In contrast, removing count supervision increases error by $3.5$--$5.8\times$ (Appendix~\ref{app:ablation}; this ratio and the $18$--$27\%$ above come from the count-input study, which normalizes daily factors by the SD of ten-day averages). Thus, recurrent-place count supervision, rather than the train--generation count mismatch, is the critical mechanism.

\textbf{Progress-aware generation provides a complementary gain. }
Removing  progress information increases MAE by $0.110$--$0.126$ SD on all three populations and reduces profile agreement.

\textbf{Other components refine rather than explain alignment.}
Layout realization has a measurable effect, while the other decode-time corrections are small or population dependent: learned recurrent-place usage and progress-aware decoding, not late deterministic corrections, perform the main behavioral work (Appendix~\ref{app:ablation}).

\textbf{City-aware grounding addresses population placement.}
Grounding mainly changes where synthetic individuals are placed in the city, substantially improving occupancy utility while leaving next-visit prediction nearly unchanged. The occupancy gain comes mainly from home-density grounding: removing the destination prior alone changes occupancy $R^2$ by only $0.003$, acts instead on cell and OD placement, and leaves behavioral fidelity, realism, and next-visit and behavior-preservation scores unchanged (Feature KS $2.05\times$ vs.\ $2.04\times$; Appendix~\ref{app:grounding_prior}). Grounding as a whole slightly increases per-person behavioral error on some populations, so we treat it as a spatial fidelity--utility trade-off rather than a source of behavioral alignment (Appendix~\ref{app:grounding}).

\subsection{Robustness Beyond the Main Setting}
\label{sec:robustness_results}

The conclusions remain stable under partial behavioral specifications, alternative temporal resolution, and longer observation windows. Providing more persistent characteristics generally improves profile agreement; using YJMob's native 48 half-hour slots provides no consistent profile benefit and increases fine-grained behavioral error; and extending the horizon from ten to fifteen days produces only modest changes. 
Under YJMob-B$\rightarrow$YJMob-C transfer, every generation component, including the weights, statistics, home model, and destination prior, comes from YJMob-B; YJMob-C supplies only the requests, from test users disjoint from the training population, and the data used for scoring. The transferred model reaches feature KS $1.518$ against $1.560$ for the matched YJMob-C model, with comparable spatial fidelity and downstream utility, so \solution{} transfers across mobility scenarios within a dataset family without retraining (Appendix~\ref{app:scenario_transfer}). In a preliminary cross-city test, a core trained on Shanghai and combined with Shenzhen's home model, destination prior, and statistics places people in Shenzhen as well as Shenzhen's own model (cell JSD $0.077$ vs.\ $0.079$), so placement transfers with the city-level components, while the behavioral core is still trained on each city's own trajectories, as for every baseline (Appendix~\ref{app:cross_city}).

\subsection{The Released Synthetic Dataset}
\label{sec:release}

We release 1.16 million de-novo synthetic people (143 million hourly records), $2$--$24\times$ the size of each real population and split by exploration--return profile. No real individual underlies any record, and candidates are curated towards the real training population by discriminator rejection sampling~\cite{azadi2019drs} (Appendix~\ref{app:release}).

\textbf{Under the benchmark protocol, the released files are closer to real people than the de-novo row.}
Scored with the benchmark's code and references, five random subsamples of 1,000 released people per population reach Feature KS $1.54\times$, Realism $1.20\times$, and Dist.\ JS $0.094$, against $2.05\times$, $1.42\times$, and $0.107$ for the de-novo row of Table~\ref{tab:benchmark_mega}, with next-visit Acc@1 $0.545$. Against held-out test people, whom curation never sees, the release still reaches $1.60\times$.

\textbf{At full scale, synthetic training matches real training for next-location prediction.}
Trained on the whole release and tested on real people, a next-location model~\cite{feng2018deepmove} reaches $0.49$--$0.87$ Acc@1, $100$--$101\%$ of the same model trained on all real training people, and adding the release to the real people gives the best Acc@1 on every population (Table~\ref{tab:release_downstream}). Task, training size, and aggregation differ from the benchmark's, so these accuracies are not comparable with Table~\ref{tab:benchmark_mega}.

%% file: Files/Conclusion.tex
\section{Conclusion}
We introduced behaviorally aligned synthetic human mobility generation, shifting the goal from producing plausible trajectories alone to generating individuals whose mobility reflects an intended behavioral description. \solution{} realizes this through a structured combination of spatial scaffold generation, multi-day planning, closed-loop trajectory realization, and city grounding. Across five heterogeneous populations and eleven published generators, the resulting trajectories preserve strong individual behavioral alignment while remaining realistic and useful under independent evaluations. More broadly, our results suggest that synthetic mobility should be judged not only by whether generated trajectories look real, but by whether the generated individuals behave as intended.

%% file: Files/Acknowledgements.tex
\vspace{-1mm}

\section{Acknowledgement}
\label{sec:ack}

This research was partially funded by the Australian Research Council Industrial Transformation Research Hub for Future Digital Manufacturing (IH230100013).

%% file: Files/Statements.tex
\section{Ethics Statement}
Human mobility traces are privacy-sensitive and may reveal individual behavioral patterns. All source datasets used in this work contain pseudonymized or anonymized mobility records, and we make no attempt to identify or re-identify individuals. Shenzhen and YJMob are publicly available anonymized datasets, while Shanghai is a non-public, pseudonymized telecom-derived dataset used solely for research; its locations are not tower coordinates but, for each user and hour, the centroid of the user's tower positions within a 200\,m radius. We do not release any user trajectories of the Shanghai dataset: the released synthetic dataset contains only de-novo trajectories generated by \solution{}, for which no real individual provides the request, and we do not release trained model weights. Our membership-inference evaluation provides an empirical privacy audit rather than a formal privacy guarantee. We adhere to the ICLR Code of Ethics.

\section{Reproducibility Statement}
We provide an anonymous implementation and the generated synthetic dataset with the submission. Appendix~\ref{app:method_details} specifies the complete architecture, objectives, and generation procedure; Appendix~\ref{app:data} describes datasets and preprocessing; Appendix~\ref{app:benchmark_protocol} documents benchmark reproduction and adaptations; and Appendix~\ref{app:evaluation_protocol} defines the evaluation protocol. 
Appendix~\ref{app:release} documents how the released synthetic dataset was generated, curated, and evaluated.

\section{AI Use Statement}
Generative AI tools were used to provide feedback on the written manuscript and to assist with visual refinement of figures. All AI-assisted suggestions and outputs were reviewed and verified by the authors. The authors take full responsibility for the final content of this work.

%% file: Files/Appendix-v5.tex

\setcounter{topnumber}{4}
\setcounter{bottomnumber}{3}
\setcounter{totalnumber}{6}

\renewcommand{\topfraction}{0.95}
\renewcommand{\bottomfraction}{0.95}
\renewcommand{\textfraction}{0.05}

The appendix is organized as follows. Appendix~\ref{app:method_details} details the behavioral specification and every component of \solution{}, and Appendix~\ref{app:data} the five populations. Appendix~\ref{app:benchmark_protocol} documents how each published generator was ported, including native-output checks, training budgets, and the LLMob agent, and Appendix~\ref{app:evaluation_protocol} defines every metric and its real-versus-real reference. Appendices~\ref{app:alignment} and~\ref{app:population} give the full individual-level results, including the held-out traits, and the full population-level results, including what the copula supplies and what the generator realizes. Appendix~\ref{app:ablation} expands the ablations, Appendix~\ref{app:grounding_intervention} analyzes city-aware grounding, Appendix~\ref{app:robustness} reports robustness, scenario transfer, and a preliminary cross-city test, and Appendix~\ref{app:release} documents the released dataset.

\section{Detailed Methodology and Implementation}
\label{app:method_details}

This appendix provides the complete behavioral specification, derivations, architectural details, and optimization procedure omitted from the main text
for readability.

\subsection{Complete Behavioral Specification}
\label{app:behavioral_details}

The behavioral specification contains 19 persistent user characteristics and 16 daily mobility intentions. Table~\ref{tab:behavioral_features_full} shows the entire feature list.

\begin{table*}[]
\centering
\tiny
\setlength{\tabcolsep}{3pt}
\renewcommand{\arraystretch}{1.05}
\caption{\textbf{Complete multi-scale behavioral specification.} Persistent characteristics describe behavior across the complete observation window, while daily intentions describe its realization on individual days.}
\vspace{-4mm}
\label{tab:behavioral_features_full}
\resizebox{\textwidth}{!}{
\begin{tabular}{p{1.25cm}p{1.2cm}p{3.0cm}p{10.7cm}}
\toprule
\textbf{Scale} & \textbf{Group} & \textbf{Feature} & \textbf{Definition / interpretation} \\
\midrule

\multirow{19}{*}{Persistent}
& \multirow{2}{*}{Profile}
& Intermittency & Sum of the mean consecutive exploration- and return-run lengths, capturing how long an individual tends to remain in one mobility mode before switching. \\
& & Degree of return & Balance between consecutive returns and explorations; larger values indicate a stronger tendency toward familiar locations. \\
\cmidrule(lr){2-4}

& \multirow{6}{*}{Rhythm}
& Regularity & $1-N_{\mathrm{unique}}/N_{\mathrm{records}}$; higher values indicate repeated use of a relatively small repertoire of locations. \\
& & Stationarity & Fraction of consecutive observed records that remain at the same location, measuring persistence at a place over time. \\
& & Entropy & Entropy rate of the chronological location sequence, measuring uncertainty in mobility. \\
& & Predictability & Maximum theoretical predictability of the next location derived from trajectory entropy and the number of unique locations. \\
& & Diversity & Normalized diversity of distinct subsequences in the location sequence, capturing variety in sequential mobility patterns. \\
& & Dwell-time variation & Log-transformed standard deviation of consecutive dwell-run lengths, measuring variation in time spent at locations. \\
\cmidrule(lr){2-4}

& \multirow{6}{*}{Spatial}
& Radius of gyration & Log-transformed visit-weighted radius of gyration, measuring overall geographic spread around the mobility center. \\
& & Unique locations & Log-transformed number of distinct locations visited across the observation window. \\
& & $k_2$ ratio & Ratio between the radius of gyration of the two most visited locations and the overall radius of gyration, measuring concentration around dominant places. \\
& & Maximum displacement & Log-transformed maximum distance between consecutive observed locations, capturing the largest single movement. \\
& & Mean jump length & Log-transformed mean distance between consecutive observations at different locations. \\
& & Jump-length variation & Log-transformed standard deviation of non-zero consecutive movement distances. \\
\cmidrule(lr){2-4}

& \multirow{5}{*}{Anchors}
& Work presence & Fraction of days containing at least one visit to an inferred work anchor; zero indicates no work anchor. \\
& & Home--work distance & Log-transformed geographic distance between the inferred home and primary work locations. \\
& & Home--work bearing sine & Sine component of the direction from home to the primary work location. \\
& & Home--work bearing cosine & Cosine component of the direction from home to the primary work location. \\
& & Number of routine places & Log-transformed number of recurrent non-home and non-work locations used by the individual. \\

\midrule

\multirow{16}{*}{Daily}
& \multirow{6}{*}{Semantic}
& Home fraction & Fraction of observed slots during the day assigned to the HOME state. \\
& & Work fraction & Fraction of observed slots during the day assigned to the WORK state. \\
& & Exploration fraction & Fraction of observed slots during the day assigned to the EXPLORE state. \\
& & Routine-other fraction & Fraction of observed slots spent at familiar locations other than home or work. \\
& & Return-home indicator & Binary indicator of whether the individual returns home after leaving during the day. \\
& & Number of places & Log-transformed number of distinct locations visited during the day. \\
\cmidrule(lr){2-4}

& \multirow{6}{*}{Temporal}
& Departure-time sine & Sine component of the circular encoding of the first departure time from home. \\
& & Departure-time cosine & Cosine component of the circular encoding of the first departure time from home. \\
& & Return-time sine & Sine component of the circular encoding of the final return time to home. \\
& & Return-time cosine & Cosine component of the circular encoding of the final return time to home. \\
& & Active fraction & Fraction of the day spent away from the dominant inactive or home period. \\
& & Number of trips & Log-transformed number of trips made during the day. \\
\cmidrule(lr){2-4}

& \multirow{4}{*}{Spatial}
& Daily radius of gyration & Log-transformed radius of gyration computed from locations visited during that day. \\
& & Travel distance & Log-transformed total distance accumulated between consecutive locations during the day. \\
& & Dominant-bearing sine & Sine component of the dominant direction of movement during the day. \\
& & Dominant-bearing cosine & Cosine component of the dominant direction of movement during the day. \\

\bottomrule
\end{tabular}}
\vspace{-4mm}
\end{table*}

\textbf{Redundant quantities -}
Some commonly reported mobility quantities are algebraically implied by characteristics already included above. Let $\mathrm{NUL}$ denote the number of unique locations and $\mathrm{REG}$ regularity. The corresponding number of observed visits satisfies
\begin{equation}
    \mathrm{NoV}
    =
    \frac{\mathrm{NUL}}
         {1-\mathrm{REG}}.
    \label{eq:nov_identity}
\end{equation}
Likewise, because stationarity $\mathrm{STAT}$ determines the fraction of consecutive records that remain at the same location,
\begin{equation}
    \mathrm{AWT}
    =
    \frac{1}
         {1-\mathrm{STAT}}
    \label{eq:awt_identity}
\end{equation}
for the corresponding average waiting-time quantity. Including both sides of these relationships as independently specified variables would permit internally inconsistent behavioral descriptions, so we retain the minimal specification.

\textbf{Behavioral-information regimes -}
Daily intentions and location evidence are independent. The principal behavioral-information regimes are:
\begin{itemize}
    \item \textsc{Full}: all 19 persistent characteristics and all  $D\times16$ daily intentions are supplied;
    \item \textsc{Partial}: all persistent characteristics and a subset of the daily-intention grid are supplied; and
    \item \textsc{Persistent-only}: only the 19 persistent characteristics are supplied and day-to-day behavior is generated by the model.
\end{itemize}
Separately, the recurrent-place repertoire may be fully known, partially known, or entirely absent. Location evidence therefore describes where this particular individual is known to go, rather than providing additional behavioral characteristics.

\textbf{De-novo generation -}
For generation without an underlying real individual, we fit a Gaussian copula to the persistent-characteristic vectors of the training population and sample
\begin{equation}
    \tilde{\mathbf{c}}^{u}
    \sim
    p_{\mathrm{copula}}(\mathbf{c}^{u}).
    \label{eq:denovo}
\end{equation}
The sampled characteristic vector is then passed through the persistent-only generation path.

\subsection{Home Location Model}
\label{app:home_model}

The Home Location Model is city-specific and trained separately from the core trajectory generator.

\textbf{Residential support -}
Candidate homes are drawn from a mixture of the empirical training-home distribution and a spatially smoothed estimate:
\begin{equation}
    p_{\mathrm{home}}(c)
    =
    (1-\epsilon)\,p_{\mathrm{emp}}(c)
    +
    \epsilon\,p_{\mathrm{KDE}}(c;\sigma).
    \label{eq:home_density}
\end{equation}
The empirical term preserves observed residential concentration, while the smoothed term extends support to plausible cells not occupied by a training user. The mixture weight $\epsilon$ and bandwidth $\sigma$ are chosen using held-out likelihood. Each candidate cell $c$ is represented by $\boldsymbol{\phi}(c)\in\mathbb{R}^{5}$ containing: (i) radial percentile relative to the city center, (ii) local residential-density percentile, (iii) local occupied-cell-density percentile, and (iv--v) the sine and cosine of its direction from the city center.
Percentile normalization makes these descriptors comparable across cities.

A neural scorer
\begin{equation}
    s_{\psi}
    \left(
        \mathbf{c}^{u},
        \boldsymbol{\phi}(c)
    \right)
\end{equation}
is trained with noise-contrastive ranking so that the observed home of each training individual is preferred over alternative residential candidates. At generation time, a candidate set $\mathcal{H}_u$ is sampled from ~\eqref{eq:home_density} and the final home is sampled according to
\begin{equation}
    p_{\psi}(h_u=c\mid\mathbf{c}^{u})
    =
    \frac{
        \exp s_{\psi}
        (\mathbf{c}^{u},\boldsymbol{\phi}(c))
    }{
        \sum_{c'\in\mathcal{H}_u}
        \exp s_{\psi}
        (\mathbf{c}^{u},\boldsymbol{\phi}(c'))
    }.
    \label{eq:home_sampling}
\end{equation}
The resulting home descriptor $\mathbf{h}_{u}=\boldsymbol{\phi}(h_u)$ is provided independently to the Place Layout Generator and the Trajectory Decoder.

\subsection{Canonical Recurrent-Place Generation}
\label{app:spatial_scaffold}

For individual $u$, the recurrent-place repertoire is
\begin{equation}
    \mathcal{L}_{u}
    =
    \{\ell_{u,p}\}_{p=0}^{P-1},
\end{equation}
with
\begin{equation}
    \ell_{u,p}
    =
    (
        \Delta x_{u,p},
        \Delta y_{u,p},
        n_{u,p},
        e_{u,p},
        r_{u,p}
    ),
\end{equation}
where $(\Delta x,\Delta y)$ is the coordinate relative to home, $n$ is expected visitation count, $e$ denotes whether the slot exists, and $r$ denotes its semantic role. The canonical slot order is HOME, up to two WORK anchors, followed by remaining ROUTINE locations in descending visit count. Locations visited only once are not represented as recurrent slots and are handled by the novel-location branch.

The Place Layout Generator is an autoregressive GRU. For each slot it predicts: (i) an existence Bernoulli logit; (ii) a six-component two-dimensional Gaussian mixture for the canonical coordinate; and (iii) $\log(1+n_p)$, the expected recurrent visitation count.

\textbf{Canonical frame -}
Training layouts are expressed relative to home, rotated to a shared reference orientation, and normalized by spatial scale. The generator therefore learns the stochastic shape of recurrent layouts rather than having to approximate known geometric transformations.
At generation time, the sampled canonical location $\hat{\mathbf{l}}_p$ is transformed into the requested frame using ~\eqref{eq:similarity_transform} of the main paper. The requested home--work bearing supplies orientation, while the requested spatial extent determines scale.

\textbf{Discrete structure -}
Work presence directly determines whether the  work anchor is instantiated. The requested number of routine places is recovered from its logarithmic representation as
\begin{equation}
    N_{\mathrm{routine}}
    =
    \operatorname{round}
    \left[
        \operatorname{expm1}
        \left(
            c_{\log N_{\mathrm{routine}}}
        \right)
    \right].
\end{equation}

\textbf{Anchor-preserving spatial scaling -}
When home, work, or supplied evidence is fixed, these anchors must not be moved simply to satisfy overall spatial scale. Let $W$ denote total visitation weight; $(Q_A,\mathbf{a})$ the weighted second and first moments of anchored places; and $(Q_F,\mathbf{f})$ the corresponding moments of free places. Scaling only the free coordinates by $s$ gives
\begin{equation}
    W r_g^2(s)
    =
    Q_A+s^2Q_F
    -
    \frac{
        \|\mathbf{a}+s\mathbf{f}\|_2^2
    }{W}.
    \label{eq:scale_constraint}
\end{equation}
We solve the resulting quadratic for the positive root. This allows requested global spatial extent to be approached without changing
fixed anchor geometry. Because the recurrent repertoire excludes one-off exploration whereas the behavioral radius of gyration is measured over the complete trajectory, a training-derived repertoire-to-trajectory correction is applied to the requested scale.

\subsection{Trajectory-Level Behavioral Targets}
\label{app:behavioral_targets}

Several persistent characteristics are global statistics of the generated trajectory and therefore cannot be directly attached to one autoregressive step. We convert compatible characteristics into quantities that can be monitored during decoding.

Let $N^\star$ denote the desired number of observed events. Using the relationship in ~\eqref{eq:nov_identity},
\begin{equation}
    N^\star
    =
    \min
    \left(
        T,\,
        \frac{\mathrm{NUL}}
             {1-\mathrm{REG}}
    \right).
    \label{eq:record_target}
\end{equation}

Let $E^\star$ denote the target number of exploration events. The exploration--return profile is parameterized by intermittency $\mu$ and degree of return $\alpha$. The corresponding target exploration and return run lengths are
\begin{align}
    m_E
    &=
    \mu
    \frac{\cos\alpha}
         {\sin\alpha+\cos\alpha},
    \\
    m_R
    &=
    \mu
    \frac{\sin\alpha}
         {\sin\alpha+\cos\alpha}.
\end{align}
The implied target number of exploration/return runs is
\begin{equation}
    K^\star
    =
    \frac{E^\star}{m_E}
    +
    \frac{N^\star-E^\star}{m_R}.
    \label{eq:run_target}
\end{equation}
Stationarity determines the desired number of repeated consecutive observations:
\begin{equation}
    S^\star
    =
    \mathrm{STAT}(N^\star-1).
    \label{eq:stay_target}
\end{equation}
The requested mean jump length $J^\star=\operatorname{expm1}(c_{\log J})$, with $c_{\log J}$ the requested log mean jump length, sets the target total distance over the $N^\star-1-S^\star$ moves of the trajectory:
\begin{equation}
    D^\star
    =
    J^\star\,(N^\star-1-S^\star).
    \label{eq:jump_target}
\end{equation}
Together with the corresponding repertoire-size and related quantities, these targets form the compact trajectory-level representation supplied to the planner, decoder initialization, and progress tracker.

\subsection{Multi-Day Planner}
\label{app:planner}

The Multi-Day Planner is a 4-layer, 4-head, pre-normalized Transformer encoder operating over the $D$ day tokens. For day $d$, its input contains: the persistent user characteristics, the supplied daily intentions $\mathbf{c}^{d}_{d}\odot\mathbf{m}^{d}_{d}$, the mask $\mathbf{m}^{d}_{d}$, calendar/time information, and the trajectory-level behavioral targets.

It produces
\begin{equation}
    (\mathbf{h}^{d}_{1},\ldots,\mathbf{h}^{d}_{D})
    =
    f_{\mathrm{plan}}
    \left(
        \mathbf{c}^{u},
        \mathbf{C}^{d}\odot\mathbf{M}^{d},
        \mathbf{M}^{d},
        \mathbf{w},
        \mathbf{b}_{u}
    \right),
    \label{eq:planner}
\end{equation}
where $\mathbf{b}_{u}$ denotes the trajectory-level targets. The planner is intentionally bidirectional. All supplied daily intentions for the complete generation window are known before the first hour is generated, so future requested days need not be hidden when forming the representation of an earlier day. An auxiliary mixture head predicts masked daily intentions as a representation-learning objective. Its samples are not inserted into the generation path: when intentions are absent, their realization remains the responsibility of the trajectory decoder.

\subsection{Place Encoding and Trajectory Decoder}
\label{app:decoder}

Each recurrent place is encoded into a fixed pointer key using an MLP:
\begin{equation}
    \mathbf{k}_{p}
    =
    f_{\mathrm{place}}
    \left(
        \Delta x_p,
        \Delta y_p,
        \log(1+n_p),
        e_p,
        r_p
    \right).
    \label{eq:place_encoding}
\end{equation}
During training, $n_p$ is the visitation count extracted from the target recurrent-place table, whereas at generation time this input is supplied by the Place Layout Generator's predicted count. We evaluate this train--generation asymmetry directly in Appendix~\ref{app:ablation}. The same encoder is used for generated recurrent places and supplied spatial evidence, so both enter the temporal decoder through the same representation. The Causal Trajectory Decoder is a 3-layer GRU spanning all $T=240$ hours. Its hidden state is initialized from the persistent characteristics, trajectory-level targets, and home context:
\begin{equation}
    \mathbf{H}_{0}
    =
    f_{\mathrm{init}}
    \left(
        \mathbf{c}^{u},
        \mathbf{b}_{u},
        \mathbf{h}_{u}
    \right).
    \label{eq:decoder_home}
\end{equation}

At hour $t$, its input is
\begin{equation}
\begin{split}
    \mathbf{z}_{t}
    =
    [&
      \mathbf{h}^{d}_{d(t)};
      \mathbf{e}^{\mathrm{hour}}_t;
      \mathbf{e}^{\mathrm{day}}_{d(t)};
      \mathbf{e}(y_{t-1});
      \mathbf{q}^{\mathrm{prog}}_t;\\
     &\mathbf{c}^{u};
      \mathbf{c}^{d}_{d(t)}
      \odot
      \mathbf{m}^{d}_{d(t)};
      \mathbf{m}^{d}_{d(t)}
    ].
    \label{eq:decoder_input}
\end{split}
\end{equation}
Providing the masked daily intentions directly prevents all day-level information from having to pass through the planner bottleneck. The decoder emits
\begin{equation}
    y_t
    \in
    \{
        0,\ldots,P-1,
        \mathrm{NOVEL},
        \mathrm{MISSING}
    \}.
\end{equation}

For recurrent place $p$, pointer-style scoring is
\begin{equation}
    \ell_{t,p}
    =
    \frac{
        \mathbf{q}_{t}^{\top}\mathbf{k}_{p}
    }{
        \sqrt{d_k}
    }
    +
    b_{t,p},
    \label{eq:pointer_score}
\end{equation}
where $b_{t,p}$ depends on semantic role, whether the location has already been visited, cumulative visits, and recency. This preserves a fixed place identity while allowing its desirability to change as the trajectory evolves.

\subsection{Behavioral Progress Tracking}
\label{app:progress_tracking}

After every emitted hour, the Behavioral Progress Tracker updates causal statistics including: (i) number of observations emitted; (ii) number of distinct places discovered; (iii) exploration and return counts; (iv) exploration--return run structure; (v) repeated consecutive stays; (vi) current exploration/return run length; (vii) current dwell length; and (viii) remaining time in the current day and complete trajectory.
The tracker exposes not only accumulated values but normalized quantities still owed. Quantities still owed are computed only for the trajectory-level targets of Appendix~\ref{app:behavioral_targets} (records, distinct places, exploration events, exploration/return runs, and repeated stays), for the remaining mean-jump discrepancy, which only the novel-location head uses and which is not fed to the network (Appendix~\ref{app:novel_generation}), and, when daily intentions are supplied, for the daily semantic demand described below; the current dwell length is exposed as state only, without a target. For a generic target $B^\star$, quantity $B_t$ already realized, and remaining horizon $T-t$, a representative progress variable is
\begin{equation}
    q_t
    =
    \frac{
        B^\star-B_t
    }{
        T-t+\epsilon
    }.
    \label{eq:generic_progress}
\end{equation}
The exploration-specific form is given in ~\eqref{eq:exploration_deficit} of the main paper. For supplied daily semantic intentions, the tracker additionally computes the remaining HOME, WORK, EXPLORE, and OTHER-ROUTINE demand within the current day. A small residual-demand adjustment is added to the corresponding token logits, encouraging the day to approach its remaining semantic intention without replacing the learned transition model.

\subsection{Novel-Location Generation}
\label{app:novel_generation}

When the decoder emits \textsc{NOVEL}, an eight-component two-dimensional Gaussian mixture predicts a home-relative coordinate. A mixture is used because novel destinations conditioned on the same trajectory state are inherently multimodal; direct $L_1$ or $L_2$ regression would instead favor a central location between plausible destinations. Multiple candidates are sampled from the mixture. The behavioral specification also describes jump behavior, so candidates are evaluated according to how they reduce the remaining discrepancy to the jump target of Eq.~\eqref{eq:jump_target}; jump-length variation and maximum consecutive displacement are not targeted and remain emergent. The mixture therefore supplies plausible stochastic destinations while the remaining behavioral demand influences which candidate is realized.

\subsection{Semantic State Construction}
\label{app:semantic_states}

A separate semantic-state head is not learned. Instead, semantic state is derived deterministically from the emitted place and its visitation history:
\begin{equation}
    s_t
    =
    \begin{cases}
        \mathrm{HOME},
            & y_t \text{ denotes home},\\
        \mathrm{WORK},
            & y_t \text{ denotes a work anchor},\\
        \mathrm{EXPLORE},
            & y_t \text{ is a first visit to a non-seeded place},\\
        \mathrm{OTHER\_ROUTINE},
            & \text{otherwise},\\
        \mathrm{MISSING},
            & y_t=\mathrm{MISSING}.
    \end{cases}
    \label{eq:semantic_state}
\end{equation}
This ensures that the semantic history used by the Progress Tracker cannot contradict the generated spatial sequence.

\subsection{City-Aware Grounding Details}
\label{app:grounding_details}

The generated trajectory is represented using abstract place identities and home-relative coordinates. Grounding maps this representation to cells of the target city. Home is grounded first. If home is supplied as evidence, the observed cell is preserved; otherwise the cell selected by the Home Location Model is used. Work anchors are grounded next, in a fixed order, to available cells nearest their intended positions and are then frozen so that later destination preferences cannot overwrite the requested anchor geometry.
For a routine or novel coordinate $\mathbf{q}$, let $\mathcal{N}_{K}(\mathbf{q})$ be the $K$ nearest currently available city cells. ~\eqref{eq:destination_grounding} is evaluated over this set:
\begin{equation}
    p(c\mid\mathbf{q})
    =
    \frac{
        \exp
        \left[
            \lambda\log P_{\mathrm{visit}}(c)
            -
            d(\mathbf{q},c)/\tau
        \right]
    }{
        \sum_{c'\in\mathcal{N}_{K}(\mathbf{q})}
        \exp
        \left[
            \lambda\log P_{\mathrm{visit}}(c')
            -
            d(\mathbf{q},c')/\tau
        \right]
    }.
\end{equation}
The neighborhood size $K$ prevents the attractiveness prior from moving a generated destination arbitrarily far from its intended coordinate. Sampling, rather than taking the maximum-probability cell, preserves population-level destination diversity. Distinct-place semantics are maintained throughout grounding: different recurrent identities cannot collapse onto the same physical cell, and newly explored cells are not reused as independent novel destinations.

\subsection{Training Objective}
\label{app:training_objective}

The Home Location Model is optimized separately using the ranking procedure in Appendix~\ref{app:home_model}. The remaining learned modules are subsequently optimized jointly. There is no user-level or day-level variational residual and no KL regularization term in the generation path.

The complete objective is
\begin{equation}
\begin{split}
    \mathcal{L}
    =\;&
    \mathcal{L}_{\mathrm{token}}
    +
    \mathcal{L}_{\mathrm{exist}}
    +
    0.15\,\mathcal{L}_{\mathrm{novel}}
    +
    0.15\,\mathcal{L}_{\mathrm{layout}}
    \\
    &+
    0.15\,\mathcal{L}_{\mathrm{count}}
    +
    0.05\,\mathcal{L}_{\mathrm{plan}}.
    \label{eq:full_training_objective}
\end{split}
\end{equation}

The terms are: (i) $\mathcal{L}_{\mathrm{token}}$: cross-entropy over recurrent-place, \textsc{NOVEL}, and \textsc{MISSING} tokens; (ii) $\mathcal{L}_{\mathrm{exist}}$: binary cross-entropy for recurrent-place existence; (iii) $\mathcal{L}_{\mathrm{novel}}$: Gaussian-mixture negative log-likelihood for novel-location coordinates; (iv) $\mathcal{L}_{\mathrm{layout}}$: Gaussian-mixture negative log-likelihood for canonical recurrent-place coordinates; (v) $\mathcal{L}_{\mathrm{count}}$: $L_1$ supervision of logarithmic recurrent visitation counts; and (vi) $\mathcal{L}_{\mathrm{plan}}$: auxiliary likelihood for masked daily intentions. Training uses AdamW with learning rate $8\times10^{-4}$ and batch size 128. The main checkpoints are trained for 150 epochs.

\subsection{Daily-Intention Masking Curriculum}
\label{app:conditioning_curriculum}

A single checkpoint is trained to operate under multiple levels of daily information. For each training example, the daily-intention matrix is masked according to a mixture of patterns: (i) all daily intentions absent; (ii) subsets of complete days supplied; (iii) subsets of behavioral dimensions supplied across all days; (iv) independently scattered day--dimension entries supplied; and (v) the complete daily specification supplied.
The curriculum prevents the model from associating partial information with a single fixed missingness pattern and enables the same checkpoint to operate under complete, partial, and persistent-only specifications.

\subsection{Home-Context Dropout}
\label{app:home_dropout}

During core-model training, residential context is removed for a random subset of training examples to reduce brittle dependence on home information.
The same dropout decision is applied simultaneously to both consumers of home context---the Place Layout Generator and the Trajectory Decoder---so the spatial and temporal branches always agree on whether residential information is available.

\subsection{Architecture Dimensions}
\label{app:architecture_dimensions}

The core generator contains approximately 12.6M parameters. The Home Location Model is city-specific, is trained separately, and is not included in this count.

\begin{table}[]
    \centering
    \tiny
    \caption{Implementation-level architecture of \solution{}.}
    \vspace{-4mm}
    \label{tab:implementation_architecture}
    \begin{tabular}{llll}
        \toprule
        \textbf{Component} & \textbf{Primary input} & \textbf{Output} & \textbf{Implementation} \\
        \midrule
        Home Location Model & persistent characteristics, city candidates & home cell & city-specific neural scorer \\
        Place Layout Generator & persistent characteristics, home, day summary & recurrent-place table & autoregressive GRU + 6-component GMM \\
        Multi-Day Planner & behavioral specification & $D$ day contexts & 4-layer, 4-head Transformer \\
        Place Encoder & recurrent-place attributes & pointer keys & MLP \\
        Behavioral Target Module & behavioral specification & trajectory/day targets & deterministic \\
        Progress Tracker & generated prefix & spent/remaining behavior & causal statistics \\
        Trajectory Decoder & day context, place keys, home, progress & one location token/hour & 3-layer GRU \\
        Novel-Location Head & decoder state, spatial demand & novel coordinate & 8-component 2D GMM \\
        City Grounding & generated coordinates, city support & final cell sequence & density-aware spatial grounding \\
        \bottomrule
    \end{tabular}
\end{table}

The Multi-Day Planner has width 384. The Place Encoder produces 192-dimensional recurrent-place keys. The Causal Trajectory Decoder is a 3-layer GRU of width 512. Further dataset-specific grounding hyperparameters and sampling settings are reported with the experimental configuration.

\section{Datasets and Preprocessing}
\label{app:data}

All main experiments use ten consecutive days with 24 hourly slots per day. Train, validation, and test partitions are user-disjoint. Table~\ref{tab:dataset_full} summarizes the resulting population sizes, splits, observation sparsity, recurrent-place capacity, and spatial resolution used throughout the evaluation.

\begin{table}[]
\centering
\tiny
\caption{Processed populations and user-disjoint splits.}
\vspace{-4mm}
\label{tab:dataset_full}
\begin{tabular}{lrrrrrrl}
\toprule
Population & Users & Train & Validation & Test & Missing & Place cap. & Grid \\
\midrule
Shanghai & 58,473 & 40,934 & 8,772 & 8,767 & .250 & 48 & 200\,m \\
Shenzhen & 12,738 & 8,917 & 1,911 & 1,910 & .514 & 48 & 200\,m \\
YJMob-A & 68,044 & 47,631 & 10,206 & 10,207 & .521 & 128 & 500\,m \\
YJMob-B & 18,004 & 12,602 & 2,701 & 2,701 & .489 & 128 & 500\,m \\
YJMob-C & 16,892 & 11,824 & 2,534 & 2,534 & .548 & 128 & 500\,m \\
\bottomrule
\end{tabular}
\end{table}

As shown in Table~\ref{tab:dataset_full}, Shanghai and Shenzhen are cellular-network-derived populations. Shanghai is a non-public, pseudonymized telecom-derived mobility dataset collected in metropolitan Shanghai over ten days. User identities and cell-tower infrastructure are not included, and locations are not tower coordinates: each is the centroid of the user's tower positions during the hour, within a 200\,m radius, which we map to the grid cells of Table~\ref{tab:dataset_full}. Shenzhen is a publicly available anonymized cellular mobility dataset~\cite{zhang2015urbancps}. Shenzhen is substantially sparser, with approximately half of its hourly slots unobserved. This matters for reconstruction-based quantities because an apparently simple behavioral statistic can be unrecoverable when the underlying trace is sparse. YJMob100K~\cite{yabe2024yjmob} is originally provided at 30-minute resolution on a 500\,m grid. YJMob-A comes from the first business-as-usual cohort. YJMob-B and YJMob-C use the same second source cohort under business-as-usual and emergency conditions, respectively. Thus A versus B changes cohort, whereas B versus C changes mobility scenario within the same dataset family. For the main protocol, YJMob is evaluated on the common hourly representation. Appendix~\ref{app:robustness} separately evaluates the native 48-slot
half-hour representation. The semantic state vocabulary is
\[
\mathcal{S}
=
\{
\textsc{Home},
\textsc{Work},
\textsc{OtherRoutine},
\textsc{Explore},
\textsc{Missing}
\}.
\]
For each trajectory, we infer \textsc{Home} as the modal cell during 02:00--05:00 and up to two \textsc{Work} anchors as the modal non-home cells during 10:00--11:00 and 14:00--16:00, respectively; occurrences of these anchor cells are then assigned their corresponding semantic states. We retain \textsc{Work} as a distinct state because whether and how an individual visits work directly shapes both persistent characteristics, such as work presence and home--work geometry, and daily intentions, such as work allocation and departure--return behavior. Missing observations are represented explicitly rather than forward filled. The recurrent-place capacity is $P=48$ for Shanghai/Shenzhen and $P=128$ for YJMob, as reported in Table~\ref{tab:dataset_full}. HOME occupies the first recurrent slot, followed by available WORK anchors and recurrent non-work locations. One-off exploration is generated through the novel-location branch rather than occupying a permanent recurrent slot.

\section{Benchmark Reproduction Protocol}
\label{app:benchmark_protocol}

\subsection{Published Generators}

\begin{table}[]
\centering
\tiny
\caption{Published generators used in the common benchmark.}
\vspace{-4mm}
\label{tab:benchmark_methods}
\begin{tabular}{llll}
\toprule
Method & Venue & Family & Native generated object \\
\midrule
MIRAGE~\cite{deng2025mirage} & KDD'25 & neural EPR/TPP & mobility events \\
Marionette~\cite{deng2025marionette} & KDD'25 & TPP + diffusion & contextual mobility events \\
PATEGAIL++~\cite{ma2026pategail} & ICLR'26 & imitation learning & grid state--action sequence \\
DiffTraj~\cite{zhu2023difftraj} & NeurIPS'23 & diffusion & GPS-coordinate trajectory \\
ControlTraj~\cite{zhu2024controltraj} & KDD'24 & conditional diffusion & road/GPS trajectory \\
UPGLD~\cite{song2025profile} & TKDD'24 & latent diffusion & discrete locations \\
CoDiffMob~\cite{zhang2025noise} & WWW'25 & diffusion & continuous trajectory \\
LLMob~\cite{wang2024llmob} & NeurIPS'24 & LLM agent & daily activity plans (place, time) \\
DITRAS~\cite{pappalardo2018ditras} & DMKD'18 & mechanistic & hourly location sequence \\
TimeGeo~\cite{jiang2016timegeo} & PNAS'16 & mechanistic & temporal location sequence \\
EPR~\cite{song2010epr} & Nat. Phys.'10 & mechanistic & exploration/return sequence \\
\bottomrule
\end{tabular}
\end{table}

The common benchmark covers eleven published generators spanning neural temporal point processes, imitation learning, diffusion models, LLM agents, and classical mechanistic mobility processes. Table~\ref{tab:benchmark_methods} lists the complete benchmark set together with each method's venue, model family, and native generated object. For every method in Table~\ref{tab:benchmark_methods}, each benchmark release contains $n=1{,}000$ individuals per population. All outputs are converted to a common $10\times24$ city-cell sequence with an explicit missing value when the generator emits no observation. The same feature extractor, realism scorer, spatial evaluator, downstream task code, diversity analysis, and membership-inference audit are then applied to every corpus. MIRAGE, DITRAS, TimeGeo, and EPR provide the cleanest primary comparisons because their native generated objects in Table~\ref{tab:benchmark_methods} already represent repeated individual places or temporal location sequences. The remaining methods require stronger representation or task transfer. They are retained for field coverage, but no central conclusion relies on their degraded transferred-port behavior.

\subsection{Method-Specific Adaptations}

Because the native generated objects in Table~\ref{tab:benchmark_methods} differ substantially, each method requires an explicit conversion into the common evaluation representation. Table~\ref{tab:benchmark_adaptations} summarizes these adaptations and distinguishes close representation matches from transferred references.

\begin{table*}[]
\centering
\tiny
\caption{Important adaptations used by the common benchmark.}
\vspace{-4mm}
\label{tab:benchmark_adaptations}
\begin{tabular}{p{1.0cm}p{3.4cm}p{8.3cm}}
\toprule
Method & Native object & Adaptation \\
\midrule
MIRAGE & continuous-time discrete-place events & extended to ten days; event places mapped to city cells and projected onto the common hourly representation \\
DITRAS & hourly discrete-place sequence & city-specific tessellation, density, and mobility statistics fitted to each training population \\
TimeGeo & home/work/other temporal sequence & city-specific temporal/spatial parameters; output aggregated to the common hourly representation  \\
EPR & exploration/preferential-return process & exploration destinations defined on the common city tessellation and population-specific mobility statistics fitted on training data \\
PATEGAIL++ & grid state--action policy & common grid vocabulary and 240-step generation horizon  \\
DiffTraj & continuous GPS trajectory & generated coordinates snapped to the common spatial grid and hourly sequence  \\

ControlTraj & conditional road/GPS trajectory & continuous output mapped to the common city grid and hourly sequence  \\
CoDiffMob & continuous trajectory & coordinates discretized onto the common city grid \\
Marionette & contextual continuous-time mobility events & horizon and category vocabulary translated to the common representation; training budget adapted to available population sizes; at most 20,000 training people \\
UPGLD & latent discrete-location sequence & location vocabulary adapted to each city and converted to the common horizon \\
LLMob & LLM-planned daily check-ins (place, time) & each synthetic person is the agent of one training donor, whose ten days form its history; places named by region and cell identifier, as cells carry no venue types; one check-in per observed hour, placed in its hour; the retired GPT-3.5-turbo-0613 replaced by the open-weight gpt-oss-20b, run locally at the authors' temperature \\
\bottomrule
\end{tabular}
\end{table*}

As indicated by the final column of Table~\ref{tab:benchmark_adaptations}, MIRAGE, DITRAS, TimeGeo, and EPR require comparatively limited representation transfer. The remaining methods are therefore treated as broader field-coverage references. For PATEGAIL++, generation-quality comparisons use its zero-noise arm so that trajectory quality is not confounded with the extra distortion introduced by its privacy mechanism. Several transferred ports in Table~\ref{tab:benchmark_adaptations} produce degenerate behavior on at least one population. Additional training-budget checks were conducted where feasible. These checks characterize the evaluated port rather than establishing a claim about the original published system, and no main-paper conclusion is based solely on such failures. All methods include repeated generation and multi seed testing. Appendix~\ref{app:native_budget} scores the primary comparisons on their native outputs and reports their training budgets.

\textbf{LLM-agent reference -}
\label{app:llmob}
LLMob~\cite{wang2024llmob} has no trained weights: a large language model acts as one resident, first identifying the person's activity pattern and then planning one day at a time from that pattern and a daily motivation. We run LLMob-E, the evolving-motivation mode of the authors' release, with their prompts, personas, and parsing and retrieval code unchanged. Each synthetic person is the agent of one training donor outside the scored and null cohorts, whose ten days form its history at one check-in per observed hour; places are named by their region on a $4\times4$ grid and their cell identifier, since cells carry no venue types, and each planned check-in is placed in its hour. GPT-3.5-turbo-0613, used in the original paper, is retired, so we run the open-weight gpt-oss-20b\footnote{\url{https://huggingface.co/openai/gpt-oss-20b}} locally at the authors' temperature of $0.6$, which keeps every trajectory on our own servers; one of the 5,000 agents produced no output and is scored as a person without records. LLMob plans seven to ten check-ins a day, so $61$--$72\%$ of its hours are unobserved, against $25$--$55\%$ in the real data; its gap therefore lies mainly in record-sequence characteristics such as stationarity and dwell-time variation, while characteristics that depend only on the places visited are less affected. Because each agent's prompt lists its donor's places, its train similarity in Table~\ref{tab:benchmark_mega} exceeds one; as for the other transferred references, its row there is one generation draw. We do not port ELLMob~\cite{wang2026ellmob} or CoPB~\cite{shao2026copb}, which condition on textual descriptions of societal events and on demographic profiles, intention labels, and intention-typed places, respectively; the five populations provide none of these.

\textbf{Cost and control of LLM agents -}
LLM agents trade efficiency and control for flexibility. Our LLMob run makes about 250 model calls per synthetic person (1.24 million for 5,000 people), so generating the 1.16 million people of our release this way would take about 290 million calls, whereas \solution{} generates each person with one decoding run of a 12.6M-parameter network (Appendix~\ref{app:architecture_dimensions}). LLMob also conditions each agent on a history and a daily motivation without checking the generated days against requested characteristics, whereas \solution{} tracks the request throughout decoding (Section~\ref{sec:closed_loop_generation}).

\subsection{Native Outputs and Training Budgets of the Primary Comparisons}
\label{app:native_budget}

The common $10\times24$ representation could disadvantage a method whose native output it cannot express, so we also score every primary comparison on its native output. A native output is written as the chronological sequence of records that the frozen feature extractor reads: each continuous-time MIRAGE event becomes a record at its own time, and each stay of a mechanistic trajectory becomes one record per hour of its length, at least one per stay, which keeps the real data's record rate and drops no visit. On every projected grid, this record path reproduces the extractor exactly. The score is the person-level gap of Fig.~\ref{fig:architecture}(a): the mean two-sample KS distance over the fifteen persistent characteristics that do not involve home--work anchors, against the benchmark's real training cohort, averaged over the three released generation draws. Besides the benchmark's EPR, whose stays are drawn in whole hours, we also run the published continuous-time EPR process with the same measured parameters.

Table~\ref{tab:native_vs_hourly} shows that the hourly projection does not drive the comparison. DITRAS and the benchmark's EPR are defined on whole-hour steps, so the hourly grid is their native output and the two readings coincide. MIRAGE's events rarely share an hour (the projection drops $0.4$--$1.5\%$ of them), and its gap is the same under both readings to within $0.001$ on every population. Continuous-time EPR changes by at most $0.005$. TimeGeo is the one method whose ten-minute stays the projection coarsens, yet its five-population gap moves only from $0.498$ to $0.478$, still $13\times$ the real--real $0.037$. At the reading of Fig.~\ref{fig:architecture}(a), which masks the dense methods with the real observation pattern, native output changes EPR and DITRAS by at most $0.001$ and TimeGeo from $0.43$ to $0.40$.

\begin{table}[]
\centering
\tiny
\caption{Person-level gap to real data on native output and after the benchmark's hourly projection: mean KS distance over fifteen persistent characteristics, mean of three generation draws. Records are read without the observation mask of Fig.~\ref{fig:architecture}(a), so EPR, DITRAS, and TimeGeo score higher here than in the figure.}
\vspace{-4mm}
\label{tab:native_vs_hourly}
\begin{tabular}{llrrrrrr}
\toprule
Method & Reading & SH & SZ & YJ-A & YJ-B & YJ-C & Mean \\
\midrule
MIRAGE & native & .291 & .182 & .333 & .385 & .340 & .306 \\
 & hourly & .292 & .183 & .333 & .384 & .340 & .306 \\
EPR (benchmark) & native & .263 & .355 & .541 & .548 & .545 & .450 \\
 & hourly & .263 & .355 & .541 & .548 & .545 & .450 \\
EPR, continuous-time & native & .277 & .357 & .537 & .553 & .545 & .454 \\
 & hourly & .282 & .360 & .539 & .555 & .547 & .457 \\
DITRAS & native & .311 & .421 & .655 & .656 & .654 & .539 \\
 & hourly & .311 & .421 & .655 & .656 & .654 & .539 \\
TimeGeo & native & .270 & .322 & .599 & .600 & .599 & .478 \\
 & hourly & .285 & .331 & .625 & .625 & .626 & .498 \\
\midrule
Real held-out sample & -- & .040 & .038 & .034 & .036 & .038 & .037 \\
\bottomrule
\end{tabular}
\end{table}

\textbf{Training budgets -}
Table~\ref{tab:primary_budget} documents how each primary comparison was fitted. MIRAGE is trained with the authors' code and default settings for their fixed 50 epochs, on at most 20,000 training people per population, a random subsample drawn once that applies to Shanghai (40,934) and YJMob-A (47,631); the $2\times$-budget run uses the same people; the mechanistic models have no trained weights, their parameters being measured on each training split. Training MIRAGE for twice the authors' budget on Shanghai and YJMob-B, or retraining it at the authors' budget, keeps its Feature KS at $5.9$--$7.8\times$, $2.8$--$4.2\times$ that of \solution{} on the same populations (three generation draws each).

\begin{table}[]
\centering
\tiny
\setlength{\tabcolsep}{3pt}
\caption{Training budgets of the primary comparisons, as shipped. Hours are wall-clock training time on one shared RTX A6000, summed over the five populations.}
\vspace{-4mm}
\label{tab:primary_budget}
\begin{tabular}{p{1.2cm}p{4.2cm}p{0.8cm}p{2.2cm}p{2.6cm}}
\toprule
Method & Training & Hours & Configurations run & Stopping rule \\
\midrule
MIRAGE & 50 epochs at batch 16 (27,900--62,500 optimizer steps) on at most 20,000 training people per population, authors' code and default settings & 3.0 & 1, plus a $2\times$-budget run whose epoch-50 snapshot is a second run at the authors' budget & fixed 50 epochs, the authors' default \\
EPR & none; parameters measured on the training split in seconds & -- & 2 & -- \\
DITRAS & none; parameters measured on the training split in seconds & -- & 2 & -- \\
TimeGeo & none; parameters measured on the training split in seconds & -- & 3 & -- \\
\bottomrule
\end{tabular}
\end{table}

\section{Complete Evaluation Protocol}
\label{app:evaluation_protocol}



\subsection{Individual Behavioral Alignment}

For requested factor $x_{u,j}$ and realized factor
$\widehat{x}_{u,j}$,
\[
\mathrm{MAE}_j
=
\frac{1}{N}
\sum_{u=1}^{N}
\frac{
|x_{u,j}-\widehat{x}_{u,j}|
}{
\sigma_j
},
\]
where $\sigma_j$ is the corresponding training-population standard deviation. We additionally report Pearson correlation $r$, regression slope, and normalized bias. A strict pass diagnostic, retained only for supplementary debugging, requires
\[
r_j\geq0.95,\qquad
b_j\in[0.8,1.25],\qquad
|\mathrm{bias}_j|\leq0.25,\qquad
\mathrm{MAE}_j\leq0.35.
\]
We do not use the number of passing factors as a headline because this thresholded statistic changes materially for factors close to the boundary. The paper's 35-dimensional score is merged: the 19 persistent quantities are evaluated under persistent-only generation, while the 16 daily quantities are evaluated when those daily intentions are explicitly supplied. The complete per-population realization results are reported earlier in Table~\ref{tab:rq1_main}, while the per-factor decomposition is given in Table~\ref{tab:factor_level_alignment}.

\subsection{Population Feature Fidelity}

For factor $j$,
\[
KS_j =
\sup_x
\left|
F_j^{\mathrm{real}}(x)
-
F_j^{\mathrm{syn}}(x)
\right|.
\]

The statistic is normalized by a matched real-versus-real sampling reference:
\[
\widetilde{KS}_j =
\frac{
KS_j
}{
Q_{0.95}\left(KS_j^{\mathrm{real-real}}\right)
}.
\]
The benchmark compares equal-size populations, so values near one indicate discrepancy of approximately the same scale as another real sample. Normalized values from different null constructions or sample sizes are never mixed. Metric robustness beyond this KS-based view is reported in Table~\ref{tab:distribution_full}.

\subsection{Independent Sequence Realism}

The realism battery uses trajectory properties not summarized directly by the 35-dimensional specification: (i) unseen length-6 motifs; (ii) unseen length-8 motifs; (iii) rare length-4 motifs; (iv) rare length-6 motifs; (v) length-4 motif total variation; (vi) length-6 motif total variation; (vii) dwell-run KS; (viii) semantic-transition total variation; (ix) daily switch-rate KS; (x) circadian state-distribution deviation; and (xi) an extreme-speed-tail diagnostic. Each is normalized by matched real-versus-real variability. The extreme-speed-tail diagnostic is unbounded and can overwhelm the mean. The headline therefore averages the ten bounded diagnostics and reports the speed tail separately. The resulting cross-method comparison is summarized in Table~\ref{tab:realism_full}. We additionally use a classifier two-sample test on the hourly sequences. Each slot is represented without cell identity using missing/stay/first-visit indicators, movement and home distances, home occupancy, and temporal features. A two-layer bidirectional GRU distinguishes $1{,}000$ generated from $1{,}000$
real trajectories under 5-fold cross-validation and three seeds; ROC-AUC near $0.5$ indicates indistinguishability.

\subsection{Spatial Fidelity}

We evaluate complementary city-level views: cell visitation density, G-Rank, origin--destination flow, OD cosine, frequent-location overlap, and time-resolved occupancy. These are deliberately separate from individual behavioral alignment because a population can contain realistic people while placing them incorrectly over the city. Table~\ref{tab:spatial_full} reports all six spatial views jointly.

\subsection{Independent Utility}

Utility follows train-on-synthetic/test-on-real (TSTR), compared with a size-matched train-real/test-real (TRTR) reference.

\textbf{Next-visit prediction -}
Unobserved hours are removed and consecutive records at one cell are collapsed into a stay. The next destination is represented using a causal person-relative vocabulary of frequent previously visited places, other previously visited places, and a new-place class.
A two-layer GRU predicts the next visit. We report Acc@1 and, in supplementary results, Acc@5. The complete per-population Acc@1 benchmark is given in Table~\ref{tab:utility_t1_full}.

\textbf{Zone occupancy -}
All visited city cells are partitioned into 256 coordinate-based spatial zones. A downstream model predicts each zone's population share using recent occupancy and temporal context. We report $R^2$. The full per-population comparison is reported in Table~\ref{tab:utility_t3_full}.

\textbf{SIR application -}
A district-level SIR process is simulated over population co-location. Its transmission rate is calibrated on real data and then fixed. We report curve MAPE. Because real-vs-real variation is substantial, this metric is treated as an application-level stress test rather than a fine-grained ranking criterion.

\subsection{Diversity and Non-Imitation}

We evaluate: (i) exact ordered-trajectory copies; (ii) nearest-training location-set Jaccard similarity; (iii) within-release pairwise location-set similarity; (iv) near-duplicate rates; and
(v) distinct city-cell coverage. Every quantity is interpreted against an equal-size real reference. In particular, low similarity to training data is not automatically good: a collapsed or random release can also lie far from every training person. The nearest-training comparison is reported in Table~\ref{tab:nearest_train},
while city-level coverage is reported separately in Table~\ref{tab:city_coverage}.

\subsection{Release-Level Privacy}

The black-box membership-inference attack asks whether a candidate real trajectory belonged to the generator's training set using only the released synthetic population. We use DOMIAS~\cite{vanbreugel2023domias}, which scores each candidate by comparing the density of the synthetic release around it with that of a reference population, in four record spaces (home cell, home location, visited places, and behavioral characteristics), and reports the strongest. It is applied identically to every generator of the cross-method benchmark, with AUC $0.5$ indicating chance-level inference. This is an empirical attack audit and not a differential-privacy guarantee. Checkpoint-level white-box privacy is not considered here as it doesn't fall within the scope, and we will only be releasing the framework and synthesized dataset. The results are reported in Table~\ref{tab:privacy_full}.

\section{Further Evaluation: Individual Behavioral Realization}
\label{app:alignment}

\subsection{Realization Mechanism Taxonomy}

The shipped decode path divides the behavioral dimensions into three mechanism classes: (i) \textbf{A: analytically/structurally imposed} --- a closed-form value derived from the request modifies the persistent generated structure; (ii) \textbf{C: closed-loop targeted} --- a target derived from the request is tracked throughout trajectory generation; (iii) \textbf{E: emergent/learned} --- the request is available to the learned generator but no explicit realization rule targets the quantity.
Table~\ref{tab:mechanism_groups} aggregates the released-grid alignment error within these mechanism classes.

\begin{table}[]
\centering
\tiny
\caption{ Behavioral realization grouped by mechanism, pooled over five populations. }
\vspace{-4mm}
\label{tab:mechanism_groups}
\begin{tabular}{lrrr}
\toprule
Group & Factors & MAE $\downarrow$ & Mean $r$ $\uparrow$  \\
\midrule
Analytically/structurally imposed & 6 & .276 & .864  \\
Closed-loop targeted & 10 & .129 & .955  \\
Emergent/learned & 19 & .167 & .929  \\
\quad no imposed structure & 7 & .128 & .922  \\
\midrule
All & 35 & .175 & .925  \\
\bottomrule
\end{tabular}
\end{table}

The comparison in Table~\ref{tab:mechanism_groups} shows that closed-form installation does not guarantee that the same quantity is visible after trajectory realization and city grounding. In fact, the analytically/structurally imposed group has the largest mean released-grid error, whereas closed-loop targeted factors are the most accurately realized on average.
This is particularly relevant for recurrent anchors: an internally placed work or routine location affects the released factor only if the emitted trace uses the location sufficiently for the external extractor to recover it.
The seven most conservative emergent quantities are
\[
\{
\textit{return\_home\_flag}, \textit{dep\_sin}, \textit{dep\_cos}, \textit{ret\_sin}, \textit{ret\_cos}, \textit{day\_bearing\_sin}, \textit{day\_bearing\_cos}
\}.
\]
None is directly written into persistent structure or supplied with an explicit residual-demand realization rule. As summarized in Table~\ref{tab:mechanism_groups}, this subset still reaches MAE $0.128$ SD and mean $r=0.922$.

\subsection{Factor-Level Alignment}
\label{app:factorlevelalignment}

Table~\ref{tab:factor_level_alignment} expands the mechanism-level summary of Table~\ref{tab:mechanism_groups} to every individual behavioral dimension.
This table is the most detailed view of where request realization succeeds and where substantial error remains.

\begin{table*}[]
\centering
\tiny
\caption{ Factor-level request--realization alignment pooled across the five populations. }
\vspace{-4mm}
\label{tab:factor_level_alignment}
\begin{tabular}{llrrrrr}
\toprule
Factor & Type & MAE$_{\mathrm{SD}}$ $\downarrow$ & $r$ $\uparrow$ & Slope & Bias$_{\mathrm{SD}}$ & Floor \\
\midrule
intermittency & C & .075 & .964 & .974 & -.012 & .007 \\
degree\_of\_return & C & .122 & .983 & 1.031 & -.043 & .006 \\
regularity & C & .044 & .996 & .992 & -.008 & .005 \\
stationarity & C & .087 & .983 & .992 & .006 & .012 \\
entropy & E & .169 & .975 & 1.011 & .059 & .011 \\
predictability & E & .219 & .957 & 1.002 & -.074 & .012 \\
diversity & E & .121 & .958 & 1.105 & .006 & .010 \\
log\_dwell\_std & E & .184 & .952 & .982 & .030 & .015 \\
log\_rog & A & .183 & .974 & .919 & -.136 & .081 \\
log\_unique & C & .051 & .994 & .990 & .011 & .006 \\
k2\_ratio & E & .506 & .658 & .658 & .177 & .125 \\
log\_mdist & E & .322 & .898 & .889 & -.049 & .118 \\
log\_jump\_mean & C & .355 & .953 & .981 & .292 & .118 \\
log\_jump\_std & E & .261 & .931 & .933 & -.029 & .107 \\
work\_presence & A & .357 & .808 & .780 & .047 & .044 \\
log\_home\_work\_km & A & .220 & .850 & .822 & .027 & .057 \\
hw\_bearing\_sin & A & .260 & .813 & .807 & -.002 & .089 \\
hw\_bearing\_cos & A & .261 & .809 & .814 & .010 & .081 \\
log\_n\_routine & A & .376 & .932 & .915 & -.356 & .012 \\
home\_frac & C & .095 & .943 & .947 & .035 & .017 \\
work\_frac & C & .178 & .884 & .872 & .008 & .030 \\
exploration\_frac & C & .089 & .963 & 1.015 & .038 & .005 \\
routine\_other\_frac & C & .191 & .888 & .856 & -.075 & .022 \\
return\_home\_flag & E & .132 & .897 & .888 & .004 & .015 \\
log\_day\_places & E & .099 & .977 & .983 & -.018 & .008 \\
dep\_sin & E & .048 & .970 & .971 & -.006 & .009 \\
dep\_cos & E & .039 & .980 & .980 & -.001 & .010 \\
ret\_sin & E & .073 & .964 & .949 & .021 & .010 \\
ret\_cos & E & .066 & .968 & .958 & .013 & .011 \\
active\_frac & E & .060 & .971 & .967 & -.011 & .012 \\
log\_day\_trips & E & .067 & .979 & .998 & -.023 & .010 \\
log\_day\_rog & E & .123 & .971 & .905 & -.033 & .060 \\
log\_day\_travel\_dist & E & .143 & .962 & .899 & -.016 & .066 \\
day\_bearing\_sin & E & .275 & .827 & .820 & .002 & .118 \\
day\_bearing\_cos & E & .263 & .848 & .856 & .002 & .115 \\
\bottomrule
\end{tabular}
\end{table*}

\begin{figure}
  \includegraphics[width=\linewidth]{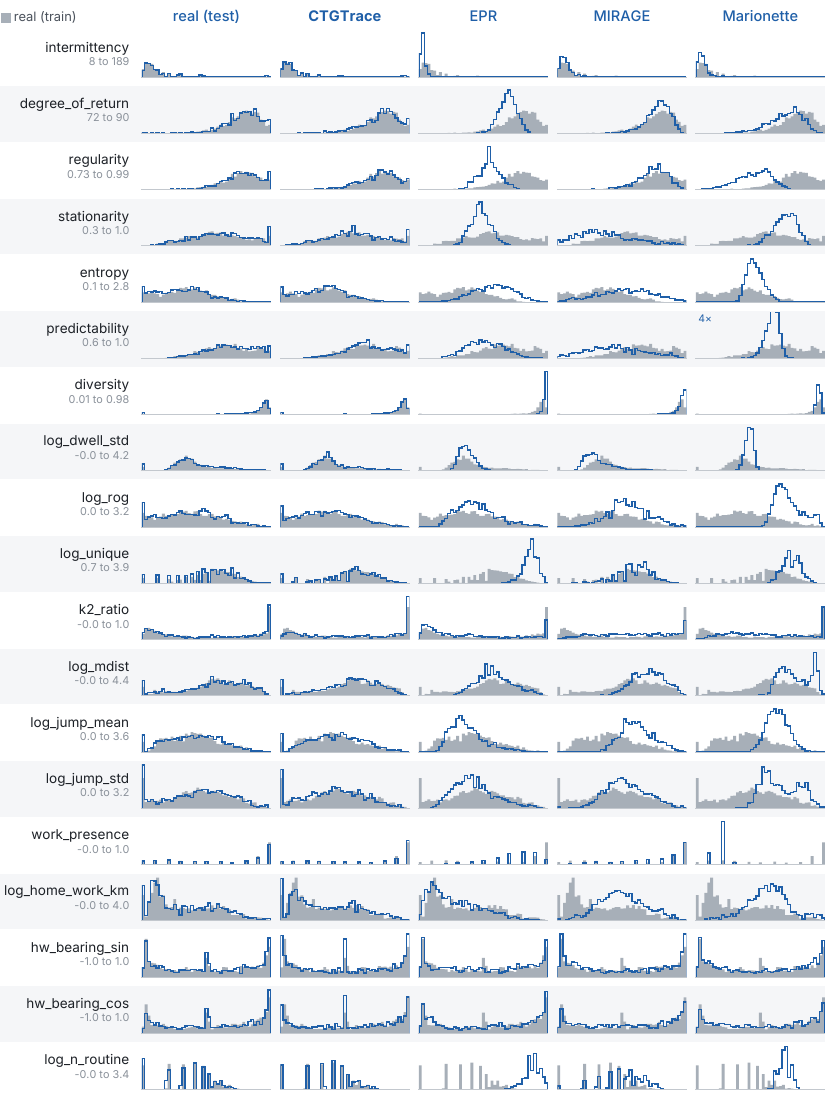}
   \vspace{-6mm}
  \caption{\textbf{Persistent user characteristics.} Each row is one feature: real (train) in grey, and the population named by the column in blue. Panels in a row share the x-range (given under
the feature name) and the density scale, capped at three times the real peak; a curve running past the top is labelled with the multiple it reaches.}
  \vspace{-4mm}
  \label{fig:userfeat}
\end{figure}

\begin{figure}
  \includegraphics[width=\linewidth]{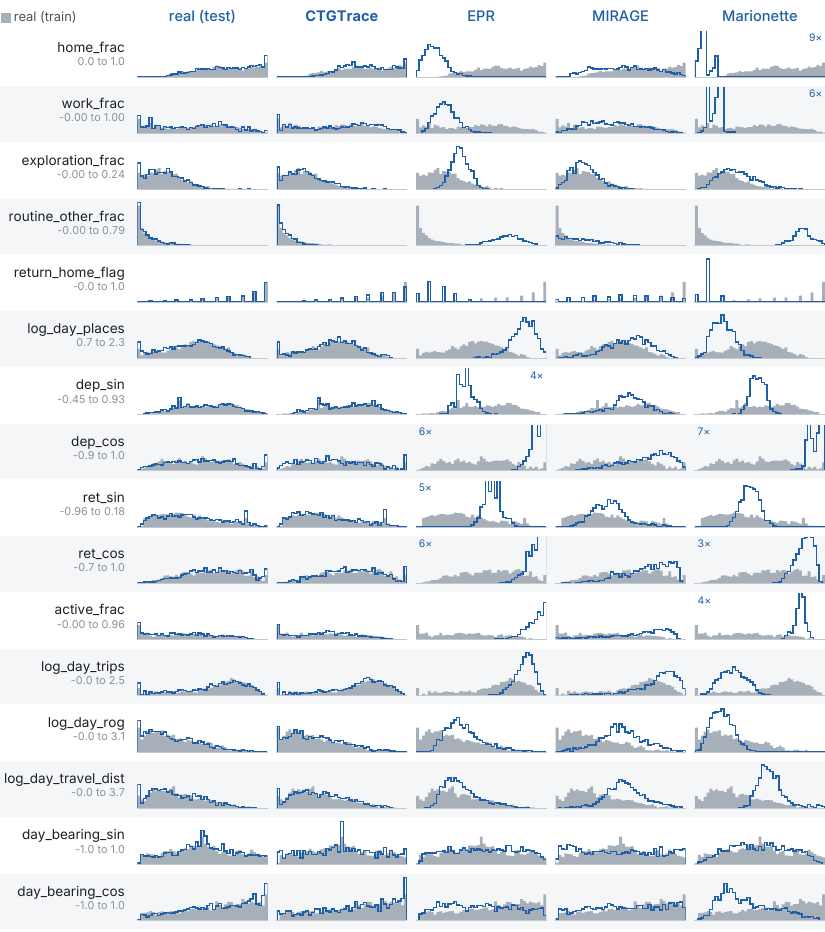}
   \vspace{-6mm}
  \caption{\textbf{Daily mobility intentions.} As above, for the 16 daily features.}
  \vspace{-4mm}
  \label{fig:dayfeat}
\end{figure}

Table~\ref{tab:factor_level_alignment} shows that the largest residual errors occur for $k2\_ratio$, maximum displacement, recurrent-place reconstruction,  and bearing quantities. These are also among the quantities most affected by reconstructing persistent spatial structure from the final finite-resolution released trajectory. Conversely, regularity, stationarity, distinct-location count, and several daily temporal factors exhibit very low errors and correlations close to one. 
Figs.~\ref{fig:userfeat} and ~\ref{fig:dayfeat} show the Shanghai population feature distributions of the real held-out dataset and synthetic datasets created by \solution{}, EPR, MIRAGE and Marionette generators compared to real train split.

\subsection{Request-Conditioned Mechanistic Baseline}
\label{app:request_epr}

Most published generators lack a paired behavioral-request interface. We therefore construct Optimized Request-EPR by tuning EPR's person-specific parameters $(\rho,\gamma,\alpha,\beta,\tau)$ from each request alone and evaluating a fresh generated trajectory; the requester's real trajectory is never exposed to the optimizer. Because EPR cannot express the full behavioral vocabulary, paired evaluation is restricted to the four compatible requested quantities. Table~\ref{tab:request_epr_release} supplements the main-text comparison with mean profile agreement and release-level quality. Requester-specific calibration therefore improves EPR's ability to follow a request but does not recover the broader release quality of \solution{}; mask matching largely repairs occupancy while leaving substantial population-fidelity and sequence-realism gaps.

\begin{table}[]
\centering
\tiny
\caption{\textbf{Requester-specific EPR: paired alignment and release quality.} Matched-4 MAE and profile agreement summarize paired request realization; the remaining columns evaluate the resulting complete synthetic release.}
\vspace{-4mm}
\label{tab:request_epr_release}
\begin{tabular}{lrrrrrr}
\toprule
Method & Matched-4 MAE $\downarrow$ & Profile $\uparrow$ & KS$\times$null $\downarrow$ & Realism $\downarrow$ & Next Acc. $\uparrow$ & Occ. $R^2$ $\uparrow$ \\
\midrule
\solution{}, persistent & \textbf{.150} & \textbf{.930} & \textbf{1.41} & \textbf{.99} & \textbf{.546} & \textbf{.906} \\
Optimized Request-EPR & .480 & .753 & 8.28 & 8.11 & .481 & .729 \\
Optimized Request-EPR, mask matched & 0.396 & 0.766 & 4.56 & 4.97 & .485 & .901 \\
\bottomrule
\end{tabular}
\end{table}

\subsection{Architecture-Isolating Flat Transformer Baseline}
\label{app:flat_baseline}

We test whether the behavioral specification can be realized by direct conditional sequence generation without the structured components of \solution{}. The Flat Conditional Transformer (FCT) is a 6-layer decoder-only Transformer ($d{=}256$, 8 heads) that receives the same persistent characteristics, masked daily intentions, temporal context, and home selected by the Home Location Model, but directly predicts city cells without the recurrent-place scaffold, Multi-Day Planner, pointer mechanism, Progress Tracker, or city grounding. FCT+Prog. adds only \solution{}'s causal progress representation. Both baselines use the same data splits and daily-intention masking curriculum as \solution{}. As shown in Table~\ref{tab:flat_transformer}, direct conditioning is substantially weaker than structured generation. FCT incurs $2.96$--$10.59\times$ the persistent-request error of \solution{}. Adding progress consistently reduces this error, closing $22$--$48\%$ of the FCT-to-\solution{} gap, but FCT+Prog. still remains $2.48$--$5.96\times$ worse. Thus, progress feedback is useful, while most of the behavioral-realization advantage requires the remaining structured generation pipeline.

\begin{table}[t]
\centering
\tiny
\setlength{\tabcolsep}{3.5pt}
\caption{Architecture-isolating behavioral realization. Persistent-19 MAE is normalized by the training-population standard deviation. ``Gap'' is the fraction of the FCT-to-\solution{} error gap removed by adding progress. Lower MAE and ratio are better.}
\vspace{-4mm}
\label{tab:flat_transformer}
\begin{tabular}{lcccccc}
\toprule
Population & FCT & FCT+Prog. & \solution{} & FCT/Ours & Prog./Ours & Gap \\
\midrule
Shanghai & .556 & .468 & \textbf{.155} & 3.59$\times$ & 3.02$\times$ & 22\% \\
Shenzhen & .550 & .460 & \textbf{.186} & 2.96$\times$ & 2.48$\times$ & 25\% \\
YJMob-B & 2.807 & 1.580 & \textbf{.265} & 10.59$\times$ & 5.96$\times$ & 48\% \\
\bottomrule
\end{tabular}
\end{table}

\subsection{Held-Out Traits}
\label{app:heldout_traits}

The 35 characteristics serve both as the request and as the main evaluation axes. To test alignment on behavior that is never requested, we use seven established mobility traits that lie outside the 35 and cannot be computed from the 19 persistent characteristics (the weekday--weekend contrast relates to the daily radius of gyration, which persistent-only generation does not receive)~\cite{gonzalez2008understanding,song2010epr,goh2008burstiness,schneider2013motifs}. Their operational definitions and minimum-data rules (Table~\ref{tab:heldout_definitions}) were written in code and frozen before the code was run on any real or generated person, and all seven are reported. A trait is undefined for a person who fails its minimum-data rule; the Zipf exponent is undefined for 24\% of real Shenzhen training people and burstiness for 13\%, and on every other population for at most 6\%.

\begin{table*}[]
\centering
\tiny
\caption{Held-out traits as frozen in code. A record is an observed hour; slots run $t=24d+h$ over the ten days.}
\vspace{-4mm}
\label{tab:heldout_definitions}
\begin{tabular}{p{2.3cm}p{7.6cm}p{2.4cm}}
\toprule
Trait & Definition & Minimum data \\
\midrule
24-hour return rate & share of slot pairs $(t,t+24)$, both observed, at the same cell & one such pair \\
Day-to-day similarity & mean Jaccard index of the visited-cell sets over pairs of days with records & two days with records \\
Weekday--weekend contrast & mean daily radius of gyration (km) on Saturdays and Sundays minus that on Monday to Friday & one day of each kind \\
Exploration growth exponent & OLS slope of $\log S$ on $\log\tau$, with $\tau$ the hours since the first record and $S$ the number of distinct cells so far & 10 records (0 if one cell only) \\
Visitation Zipf exponent & minus the OLS slope of $\log n_k$ on $\log k$, with $n_k$ the records at the $k$-th most visited cell & 3 distinct cells \\
Trip-timing burstiness & $(\sigma-m)/(\sigma+m)$ of the hours between consecutive trips, a trip being two consecutive records at different cells & 3 inter-trip times \\
Daily motif profile & distribution of the person's days over motifs, a day's motif being the isomorphism class of its directed graph of visited cells and transitions (graphs with more than six nodes form one class); compared by Jensen--Shannon divergence (base 2) & one day with records \\
\bottomrule
\end{tabular}
\end{table*}

\textbf{Paired protocol -}
The requesters are the 1,000 test people of Table~\ref{tab:rq1_main}. \solution{} receives each requester's 19 persistent characteristics only, with no daily intentions and no place evidence, and generates three draws. Each generated person's trait is compared with the requester's own, as MAE in units of the trait's training SD together with Pearson $r$; for the motif profile, the score is the mean per-pair JS divergence (0 for identical, 1 for disjoint). Three references calibrate the errors: the population mean of the trait over training people, which uses no information about the requester; the held-out real person nearest to the requester in the standardized 19-characteristic space, which shows how far the specification alone determines the trait among real people; and same-request controls, namely request-calibrated EPR (Appendix~\ref{app:request_epr}), raw and mask-matched, on all five populations, and FCT and FCT+Prog (Appendix~\ref{app:flat_baseline}) on their three populations. Pairs with an undefined trait are left out.

Table~\ref{tab:heldout_paired} gives the five-population means and Table~\ref{tab:heldout_perpop} the errors per population. \solution{}'s error is below the nearest real person's on every trait and every population, in all 35 cells of Table~\ref{tab:heldout_perpop}, and below every same-request control on all seven traits (Tables~\ref{tab:heldout_paired} and~\ref{tab:heldout_fct}). On the weekday--weekend contrast no person-level predictor tracks the requester ($r=0.07$ for \solution{}, $0.06$ for the nearest real person), and the population mean predicts it best: the 19 characteristics do not determine this trait among real people either. On the three YJMob populations, the 19 characteristics determine exploration growth and burstiness only weakly, and there neither \solution{} nor the nearest real person improves much on the population mean; on burstiness, \solution{} is slightly worse than the population mean on YJMob-A and YJMob-C.

\begin{table}[]
\centering
\tiny
\setlength{\tabcolsep}{3pt}
\caption{Held-out traits, paired protocol: MAE in training SDs / Pearson $r$, five-population means (motifs: mean per-pair JS divergence).}
\vspace{-4mm}
\label{tab:heldout_paired}
\begin{tabular}{lccccc}
\toprule
Trait & Pop.\ mean & Nearest real & \solution{} & Req.-EPR & Req.-EPR, mask-m. \\
\midrule
24-hour return rate & .794 & .502 / .77 & \textbf{.465 / .82} & 1.714 / .54 & 1.702 / .54 \\
Day-to-day similarity & .806 & .317 / .90 & \textbf{.236 / .95} & .854 / .69 & .678 / .70 \\
Weekday--weekend contrast & \textbf{.567} & .758 / .06 & .674 / .07 & .798 / .05 & .864 / .02 \\
Exploration growth exponent & .797 & .619 / .65 & \textbf{.589 / .70} & .937 / .60 & .768 / .60 \\
Visitation Zipf exponent & .782 & .265 / .91 & \textbf{.138 / .97} & .725 / .66 & .570 / .63 \\
Trip-timing burstiness & .776 & .756 / .48 & \textbf{.653 / .57} & 3.357 / $-$.11 & 1.058 / .09 \\
Daily motif profile & .464 & .433 & \textbf{.399} & .471 & .498 \\
\bottomrule
\end{tabular}
\end{table}

\begin{table*}[]
\centering
\tiny
\caption{Held-out traits, paired protocol, per population: MAE of \solution{} / nearest real person / population mean (motifs: mean per-pair JS divergence).}
\vspace{-4mm}
\label{tab:heldout_perpop}
\begin{tabular}{lccccc}
\toprule
Trait & Shanghai & Shenzhen & YJMob-A & YJMob-B & YJMob-C \\
\midrule
24-hour return rate & .35 / .42 / .82 & .48 / .53 / .79 & .51 / .53 / .77 & .47 / .49 / .79 & .52 / .55 / .80 \\
Day-to-day similarity & .22 / .28 / .81 & .20 / .27 / .86 & .25 / .35 / .76 & .25 / .33 / .81 & .25 / .35 / .79 \\
Weekday--weekend contrast & .60 / .73 / .56 & .49 / .50 / .33 & .75 / .85 / .65 & .74 / .85 / .65 & .78 / .87 / .65 \\
Exploration growth exponent & .50 / .52 / .81 & .33 / .38 / .84 & .71 / .72 / .76 & .72 / .75 / .81 & .68 / .73 / .76 \\
Visitation Zipf exponent & .13 / .26 / .75 & .28 / .38 / .79 & .08 / .21 / .76 & .10 / .23 / .81 & .09 / .24 / .80 \\
Trip-timing burstiness & .44 / .58 / .80 & .50 / .61 / .79 & .79 / .89 / .77 & .75 / .83 / .76 & .79 / .86 / .76 \\
Daily motif profile & .47 / .50 / .56 & .37 / .44 / .52 & .40 / .41 / .43 & .34 / .36 / .37 & .41 / .45 / .45 \\
\bottomrule
\end{tabular}
\end{table*}

\begin{table}[]
\centering
\tiny
\setlength{\tabcolsep}{3pt}
\caption{Held-out traits with the flat-Transformer controls: MAE, mean over Shanghai, Shenzhen, and YJMob-B (motifs: mean per-pair JS divergence).}
\vspace{-4mm}
\label{tab:heldout_fct}
\begin{tabular}{lccccccc}
\toprule
Trait & Pop.\ mean & Nearest real & \solution{} & Req.-EPR & Req.-EPR, mask-m. & FCT & FCT+Prog. \\
\midrule
24-hour return rate & .799 & .478 & \textbf{.433} & 2.293 & 2.224 & 1.593 & .923 \\
Day-to-day similarity & .825 & .294 & \textbf{.224} & .839 & .743 & .981 & .521 \\
Weekday--weekend contrast & \textbf{.511} & .691 & .612 & .778 & .824 & 1.009 & 1.083 \\
Exploration growth exponent & .820 & .549 & \textbf{.516} & .816 & .717 & 1.122 & .728 \\
Visitation Zipf exponent & .784 & .290 & \textbf{.170} & .720 & .662 & 1.059 & .647 \\
Trip-timing burstiness & .781 & .675 & \textbf{.562} & 2.320 & 1.003 & .973 & .782 \\
Daily motif profile & .481 & .433 & \textbf{.394} & .544 & .534 & .520 & .458 \\
\bottomrule
\end{tabular}
\end{table}

\textbf{Daily characteristics under persistent-only generation -}
The 16 daily characteristics are never supplied in persistent-only generation, so they are held out as well. Table~\ref{tab:heldout_daily} compares each generated person's ten-day mean and day-to-day SD of every daily characteristic with the requester's. The per-person means are recovered at $0.49$ SD ($r=0.71$), closer than the nearest real person ($0.58$ SD, $r=0.64$); the day-to-day SDs are determined less by the specification, and \solution{} is again the closest ($0.75$ SD, $r=0.45$).

\begin{table}[]
\centering
\tiny
\caption{The 16 daily characteristics under persistent-only generation, where no daily intention is supplied: MAE in units of the training SD of the per-person quantity / Pearson $r$, averaged over the 16 characteristics and the five populations (FCT rows: Shanghai, Shenzhen, and YJMob-B, where \solution{} scores $0.427$ and $0.655$).}
\vspace{-4mm}
\label{tab:heldout_daily}
\begin{tabular}{lcc}
\toprule
Arm & Per-person mean & Day-to-day SD \\
\midrule
Population mean & .819 & .812 \\
Nearest real (19 characteristics) & .581 / .64 & .805 / .38 \\
\solution{}, persistent-only & \textbf{.488 / .71} & \textbf{.753 / .45} \\
Request-calibrated EPR & 1.383 / .32 & 1.289 / .08 \\
Request-calibrated EPR, mask-matched & .997 / .32 & 1.106 / .10 \\
FCT & 1.015 / .47 & 1.019 / .32 \\
FCT+Prog. & .809 / .53 & .936 / .37 \\
\bottomrule
\end{tabular}
\end{table}

\textbf{Population protocol -}
For each trait, the KS distance between a generated population and the real test people is divided by the benchmark's real-versus-real floor, the 95th percentile of 30 KS values between two 1,000-person draws from the 2,000-person training pool, as for Feature KS; the motif profile uses the JS divergence of the pooled person-day distributions with a floor of the same construction. \solution{} is the de-novo release of Table~\ref{tab:benchmark_mega} (three draws), the published methods are the benchmark's releases, and the real reference is 1,000 validation people. Table~\ref{tab:heldout_population} reports every trait: \solution{} is the closest generator on each of the seven, at $2.11\times$ on average against $4.91\times$ for MIRAGE and $8.0$--$9.2\times$ for the mechanistic models. Because the floor compares two draws from the same 2,000 training people, which share about half of them, it is tighter than for two disjoint samples; the motif column is therefore read against the real reference's $1.81$ rather than against one.

\begin{table*}[]
\centering
\tiny
\caption{Held-out traits, population protocol: KS distance of each population from real test people divided by the real-versus-real floor (motifs: JS divergence divided by its floor), five-population means.}
\vspace{-4mm}
\label{tab:heldout_population}
\begin{tabular}{lcccccccc}
\toprule
Arm & 24-h return & Day similarity & Weekday--weekend & Exploration & Zipf & Burstiness & Motifs & Mean of 7 \\
\midrule
Real reference (validation people) & \textit{1.03} & \textit{0.99} & \textit{0.98} & \textit{0.88} & \textit{1.03} & \textit{1.06} & \textit{1.81} & \textit{1.11} \\
\solution{}, de-novo & \textbf{3.10} & \textbf{1.93} & \textbf{2.42} & \textbf{1.34} & \textbf{1.18} & \textbf{2.60} & \textbf{2.21} & \textbf{2.11} \\
MIRAGE & 8.52 & 5.10 & 4.25 & 3.56 & 3.64 & 4.45 & 4.86 & 4.91 \\
DITRAS & 12.46 & 15.36 & 3.68 & 8.94 & 14.53 & 4.90 & 4.39 & 9.18 \\
DITRAS, mask-matched & 11.55 & 11.58 & 4.05 & 7.15 & 11.59 & 4.51 & 6.53 & 8.14 \\
TimeGeo & 15.21 & 6.86 & 6.64 & 7.61 & 8.80 & 2.78 & 8.11 & 8.00 \\
TimeGeo, mask-matched & 14.12 & 7.18 & 6.47 & 5.25 & 7.12 & 3.92 & 13.18 & 8.18 \\
EPR & 15.87 & 10.38 & 3.85 & 8.32 & 10.91 & 7.34 & 7.23 & 9.13 \\
EPR, mask-matched & 15.33 & 13.50 & 3.82 & 3.48 & 8.70 & 3.03 & 8.95 & 8.12 \\
\bottomrule
\end{tabular}
\end{table*}

\section{Further Evaluation: Population level}
\label{app:population}

\subsection{Population-Fidelity Robustness}
\label{app:distribution_metrics}

\begin{table*}[]
\centering
\tiny
\caption{ Mean discrepancy across thirteen conventional mobility distributions. Lower is better. }
\vspace{-4mm}
\label{tab:distribution_full}
\begin{tabular}{lrrrr}
\toprule
Method & Hellinger & Jensen--Shannon & Wasserstein/IQR & KS \\
\midrule
Real sample & .069 & .078 & .034 & .021 \\
\textbf{\solution{} de-novo}
& \textbf{.093} & \textbf{.107} & \textbf{.103} & \textbf{.058} \\
MIRAGE & .217 & .249 & .465 & .212 \\
PATEGAIL++ & .608 & .630 & 5.635 & .582 \\
DiffTraj & .625 & .664 & 5.144 & .642 \\
CoDiffMob & .709 & .739 & 6.627 & .722 \\
Marionette & .636 & .676 & 4.294 & .661 \\
UPGLD & .672 & .707 & 4.447 & .690 \\
ControlTraj & .701 & .736 & 5.923 & .720 \\
LLMob & .372 & .411 & .568 & .364 \\
DITRAS & .345 & .377 & .656 & .293 \\
TimeGeo & .345 & .382 & 1.146 & .338 \\
EPR & .295 & .325 & .556 & .264 \\
Retrieval-19 & .073 & .083 & .032 & .023 \\
\bottomrule
\end{tabular}
\end{table*}

Feature KS acts on the 35 behavioral dimensions. We additionally evaluate thirteen conventional mobility distributions using multiple statistical distances in order to test whether the population-level finding depends on a particular discrepancy measure. Table~\ref{tab:distribution_full} reports four representative metrics with different sensitivities and shows the same high-level relationship under all four representative distances. Hellinger and JS emphasize overlap of probability mass, Wasserstein measures how far misplaced mass must move, and KS measures the largest CDF discrepancy. Their agreement provides robustness to metric choice rather than four independent claims. The complete evaluation additionally includes total variation, Cram\'er--von Mises distance, energy distance, both KL directions, relative mean error, relative standard-deviation error, and relative 90th-percentile error.
Retrieval-19  is included only as a calibration instrument. Because it returns real training people, its near-real distributional score demonstrates why population fidelity alone cannot establish generation or per-person alignment.

\subsection{What the Copula Supplies and What the Generator Realizes}
\label{app:input_realized}

In de-novo generation, the Gaussian copula supplies only the 19 persistent characteristics of each requested person; the 16 daily characteristics come from the generator alone. Table~\ref{tab:input_realized} splits Feature KS accordingly, against the train cohort as in Table~\ref{tab:benchmark_mega}, and scores the copula draws themselves as a 19-column factor matrix on the same floor. The draws sit at $0.95\times$ ($0.88$--$1.01\times$ across populations). \solution{} realizes them at $2.19\times$ on the 19 characteristics it was given and at $1.90\times$ on the 16 it was not. Request-calibrated EPR (Appendix~\ref{app:request_epr}), given the identical draws, reaches $5.87\times$ on the 19 and $8.23\times$ on all 35 ($4.05\times$ and $4.55\times$ mask-matched), and \solution{} is closer on every population (all 35: $1.66$--$2.82\times$, against $6.62$--$9.42\times$, or $3.77$--$5.89\times$ mask-matched). The ordering is the same against held-out test people: $2.23$, $1.93$, and $2.09\times$ for \solution{} on the 19, 16, and 35 characteristics, against $5.80$, $11.00$, and $8.18\times$ for request-calibrated EPR. Without the destination prior (Appendix~\ref{app:grounding_prior}), the split is unchanged.

\begin{table}[]
\centering
\tiny
\caption{Feature KS$\times$null of the de-novo inputs and of the populations realized from them, against the train cohort, five-population means of three generation draws. The copula draws are scored on the 19 characteristics they supply. All-35 values are computed from unrounded scores.}
\vspace{-4mm}
\label{tab:input_realized}
\begin{tabular}{lccc}
\toprule
Arm & Persistent 19 & Daily 16 & All 35 \\
\midrule
Copula draws (input) & 0.95 & -- & -- \\
\solution{}, de-novo & \textbf{2.19} & \textbf{1.90} & \textbf{2.05} \\
\solution{}, de-novo, no destination prior ($\lambda=0$) & 2.15 & 1.91 & 2.04 \\
Request-calibrated EPR, same draws & 5.87 & 11.02 & 8.23 \\
Request-calibrated EPR, same draws, mask-matched & 4.05 & 5.15 & 4.55 \\
\bottomrule
\end{tabular}
\end{table}

\subsection{Independent Sequence Realism}
\label{app:realism}

\begin{table}[]
\centering
\tiny
\caption{ Independent sequence realism. The headline score excludes the unbounded extreme-speed-tail diagnostic. Lower is better. }
\vspace{-4mm}
\label{tab:realism_full}
\begin{tabular}{lcc}
\toprule
Method
& Realism-10 $\downarrow$
& Speed tail $\downarrow$ \\
\midrule
Real held-out & .90 & -- \\
\solution{}, full & .93$\pm$.03 & 1.3$\pm$.3 \\
\solution{}, persistent & .99$\pm$.02 & .6$\pm$.3 \\
\solution{}, de-novo & 1.42$\pm$.08 & 1.4$\pm$.4 \\
MIRAGE & 3.58$\pm$.12 & 26.9$\pm$2.5 \\
DITRAS & 5.60$\pm$.01 & 15.7$\pm$1.7 \\
TimeGeo & 6.90$\pm$.09 & 38.1$\pm$1.4 \\
EPR & 6.75$\pm$.02 & 4.6$\pm$.9 \\
\bottomrule
\end{tabular}
\end{table}

Table~\ref{tab:realism_full} reports the independent realism battery for the three \solution{} release regimes and the four primary external generators. The bounded ten-test aggregate is separated from the extreme-speed-tail diagnostic because the latter is unbounded. All three \solution{} regimes remain substantially closer to the real-data reference than the primary external generators on the bounded realism battery. The remaining deviation of \solution{} is concentrated primarily in semantic-transition and circadian structure rather than extreme movement tails. We further test raw sequence structure
with the learned two-sample classifier in Table~\ref{tab:sequence_c2st}. Although \solution{} remains distinguishable from real data, its AUC is substantially lower than the published-generator reference, confirming the same
comparative advantage under a learned diagnostic while revealing residual sequence mismatch.

\begin{table}[t]
\centering
\tiny
\caption{\textbf{Learned sequence two-sample test.} ROC-AUC averaged across five populations; values near $0.5$ indicate indistinguishability. Published refs. averages MIRAGE, EPR, DITRAS, and TimeGeo.}
\vspace{-4mm}
\label{tab:sequence_c2st}
\begin{tabular}{lc}
\toprule
\textbf{Release} & \textbf{ROC-AUC $\rightarrow .5$} \\
\midrule
Real vs.\ real & .487 \\
\solution{}, full & .566 \\
\solution{}, persistent & .606 \\
\solution{}, de-novo & .587 \\
Published refs. & .993 \\
\bottomrule
\end{tabular}
\end{table}

\subsection{Population Spatial Fidelity}
\label{app:spatial_fidelity}

\begin{table*}[]
\centering
\tiny
\caption{ Aggregate spatial fidelity averaged across five populations. }
\label{tab:spatial_full}
\begin{tabular}{lrrrrrrr}
\toprule
Metric & Real & \solution{} pers. & \solution{} de-novo & MIRAGE & DITRAS & TimeGeo & EPR \\
\midrule
OD-flow JSD $\downarrow$ & .1724 & \textbf{.2027} & .2012 & .3969 & .2378 & .3637 & .2086 \\
OD cosine $\uparrow$ & .8940 & .8684 & .8628 & .5644 & \textbf{.8691} & .8308 & .8647 \\
Per-hour density JSD $\downarrow$ & .5702 & .5877 & .5959 & .5579 & \textbf{.5515} & .6543 & .6622 \\
Cell-density JSD $\downarrow$ & .3055 & .3080 & .3075 & \textbf{.2904} & .3100 & .4359 & .4121 \\
G-Rank JSD $\downarrow$ & -- & .0084 & \textbf{.0080} & .0121 & .0174 & .0429 & .0752 \\
Top-100 overlap $\uparrow$ & -- & .229 & .233 & .290 & \textbf{.299} & .239 & .167 \\
\bottomrule
\end{tabular}
\end{table*}

Individual behavioral fidelity does not ensure that a population uses the correct parts of the city. Table~\ref{tab:spatial_full} therefore compares six complementary aggregate spatial statistics. \solution{} is the strongest on OD-flow JSD, DITRAS is strongest among the generators on OD cosine and per-hour density, and MIRAGE is strongest on cell-density JSD. Conversely, \solution{} closely preserves the ranked popularity curve. The spatial claim is therefore preservation of useful city structure, not uniform superiority.

\subsection{Full Downstream Utility and Behavior Preservation}
\label{app:utility}

\begin{table*}[]
\centering
\tiny
\caption{Next-visit Acc@1 under the common $n=1{,}000$ benchmark.}
\vspace{-4mm}
\label{tab:utility_t1_full}
\begin{tabular}{lrrrrrr}
\toprule
Method & SH & SZ & YJ-A & YJ-B & YJ-C & Mean \\
\midrule
Real & .549 & .616 & .521 & .533 & .522 & .548 \\
\solution{}, full & .546 & .609 & .516 & .530 & .521 & .544 \\
\solution{}, persistent & .547 & .610 & .519 & .531 & .522 & .546 \\
\solution{}, de-novo & .539 & .602 & .517 & .531 & .520 & .542 \\
MIRAGE & .515 & .586 & .485 & .499 & .488 & .515 \\
PATEGAIL++ & .313 & .459 & .450 & .095 & .452 & .354 \\
DiffTraj & .436 & .421 & .497 & .340 & .244 & .388 \\
CoDiffMob & .363 & .409 & .468 & .290 & .305 & .367 \\
Marionette & .489 & .521 & .214 & .188 & .213 & .325 \\
UPGLD & .449 & .537 & .200 & .211 & .197 & .319 \\
ControlTraj & .424 & .257 & .425 & .179 & .172 & .292 \\
LLMob & .370 & .525 & .337 & .385 & .354 & .394 \\
DITRAS & .452 & .460 & .296 & .291 & .315 & .363 \\
TimeGeo & .377 & .437 & .463 & .486 & .472 & .447 \\
EPR & .432 & .533 & .410 & .451 & .423 & .450 \\
\bottomrule
\end{tabular}
\end{table*}

\textbf{Next-Visit Prediction - }
Table~\ref{tab:utility_t1_full} reports next-visit Acc@1 separately for all five populations and every generator in the common benchmark. The three \solution{} regimes remain close to the real-data reference on every population. Persistent-only generation reaches mean Acc@1 $0.546$, compared with $0.548$ for real training, while de-novo generation reaches $0.542$. MIRAGE is the strongest external method at $0.515$.

\begin{table*}[]
\centering
\tiny
\caption{$R^2$ for occupancy nowcasting over 256 spatial zones.}
\vspace{-4mm}
\label{tab:utility_t3_full}
\begin{tabular}{lrrrrrr}
\toprule
Method & SH & SZ & YJ-A & YJ-B & YJ-C & Mean \\
\midrule
Real & .976 & .977 & .944 & .887 & .863 & .929 \\
\solution{}, full & .967 & .969 & .919 & .838 & .802 & .899 \\
\solution{}, persistent & .975 & .968 & .919 & .852 & .816 & .906 \\
\solution{}, de-novo & .960 & .953 & .930 & .867 & .835 & .909 \\
MIRAGE & .959 & .951 & .919 & .879 & .837 & .908 \\
PATEGAIL++ & .689 & .690 & .878 & .816 & .792 & .773 \\
DiffTraj & .680 & .613 & .769 & .281 & .169 & .502 \\
CoDiffMob & .460 & .641 & .848 & .438 & .396 & .556 \\
Marionette & .729 & .805 & -.283 & -.875 & -.041 & .067 \\
UPGLD & -.219 & .485 & -5.617 & -174.415 & -26.670 & -41.287 \\
ControlTraj & .617 & .584 & .824 & .042 & .101 & .434 \\
LLMob & .507 & .592 & .905 & .837 & .813 & .731 \\
DITRAS & .648 & .761 & .907 & .843 & .810 & .794 \\
TimeGeo & .599 & .752 & .908 & .840 & .810 & .782 \\
EPR & .617 & .758 & .907 & .837 & .805 & .785 \\
\bottomrule
\end{tabular}
\end{table*}

\textbf{Zone-Occupancy Nowcasting - }
Table~\ref{tab:utility_t3_full} provides the complementary city-level utility view by reporting $R^2$ for 256-zone occupancy nowcasting. This shows a more balanced comparison than the next-visit task. De-novo \solution{} and MIRAGE both average approximately $0.909$. Their relative ordering changes across populations, so we do not interpret the mean difference as evidence that either method uniformly dominates the other.

\textbf{Synthetic Augmentation -}
Synthetic mobility can also complement rather than replace a small real training corpus. Table~\ref{tab:augmentation} evaluates the addition of 1,000 de-novo synthetic people to a 500-person real training set. This shows a positive next-visit gain on every population. The largest increase occurs on Shenzhen $(+0.046)$, while even the smallest improvement remains positive. 
We further target the rarest mobility profile in each population. Averaged across five populations, rare-profile next-visit Acc@1 increases from $0.515$ with 500 real users to $0.542$ with unconditional synthetic augmentation and $0.553$ when the 1,000 synthetic users are sampled for the target profile; adding real users of that profile gives $0.561$ as an upper reference. Thus, behavioral targeting recovers most of the remaining augmentation benefit without changing the generator.

\begin{table}[]
\centering
\tiny
\caption{ Adding $1{,}000$ de-novo users to $500$ real training users.}
\vspace{-4mm}
\label{tab:augmentation}
\begin{tabular}{lccc}
\toprule
Population
& Real only
& + Synthetic
& $\Delta$Acc@1 \\
\midrule
Shanghai & .529 & .553 & +.024 \\
Shenzhen & .570 & .616 & +.046 \\
YJMob-A & .507 & .523 & +.016 \\
YJMob-B & .521 & .536 & +.015 \\
YJMob-C & .512 & .525 & +.013 \\
\bottomrule
\end{tabular}
\end{table}

\subsection{Diversity and Non-Imitation}
\label{app:diversity}

\textbf{Exact Copies and Detector Calibration - }
No de-novo \solution{} trajectory in the common benchmark is an exact ordered copy of a training trajectory. As a positive control, Retrieval-19 deliberately republishes real training trajectories. The detector identifies 976, 843, 989, 931, and 937 exact training copies out of 1,000 outputs on Shanghai, Shenzhen, YJMob-A, YJMob-B, and YJMob-C, respectively. Thus the absence of exact copies under de-novo generation is not explained by an insensitive test.

\textbf{Nearest Training Individual -}
Exact-copy counts do not exclude near memorization. For generated individual $u$,
\[
J_{\max}(u)
=
\max_{v\in\mathcal{D}_{\mathrm{train}}}
\frac{|C_u\cap C_v|}{|C_u\cup C_v|},
\]
where $C_u$ is the set of cells visited by the person.
Table~\ref{tab:nearest_train} compares this quantity with the corresponding similarity of an independent held-out real person to the same training set.

\begin{table}[]
\centering
\tiny
\caption{Nearest-training location-set Jaccard similarity. Table~\ref{tab:benchmark_mega} reports the ratio of the mean similarities ($0.86$); the mean of the per-population ratios is $0.89$.}
\vspace{-4mm}
\label{tab:nearest_train}
\begin{tabular}{lccc}
\toprule
Population & Held-out real & \solution{} de-novo & Ratio \\
\midrule
Shanghai & .353 & .304 & .86 \\
Shenzhen & .697 & .565 & .81 \\
YJMob-A & .193 & .178 & .92 \\
YJMob-B & .163 & .153 & .94 \\
YJMob-C & .150 & .139 & .93 \\
\bottomrule
\end{tabular}
\end{table}

Table~\ref{tab:nearest_train} shows that generated people are not systematically closer to the training set than unseen real people on any population.
This quantity must nevertheless be interpreted together with diversity: a collapsed or random corpus may also be far from every training person.

\textbf{City Coverage - }
Avoiding memorization does not guarantee adequate population diversity. Table~\ref{tab:city_coverage} therefore measures the number of distinct city cells reached by an equal-size real and de-novo population. Shanghai exhibits the clearest concentration deficit, reaching $76\%$ of the cells covered by an equal-size real sample. YJMob-A is substantially closer at $93\%$, while Shenzhen slightly exceeds the reference coverage. Combined with the within-release overlap analysis, this identifies a grounding-induced fidelity--diversity trade-off rather than evidence of training-set memorization.

\begin{table}[]
\centering
\tiny
\caption{ Distinct city cells reached by equal-size $n=1{,}000$ populations. Table~\ref{tab:benchmark_mega} reports the mean of these ratios. }
\vspace{-4mm}
\label{tab:city_coverage}
\begin{tabular}{lrrr}
\toprule
Population & Real & De-novo & Ratio \\
\midrule
Shanghai & 3,144 & 2,379 & .76 \\
Shenzhen & 542 & 577 & 1.06 \\
YJMob-A & 12,377 & 11,453 & .93 \\
YJMob-B & 13,284 & 11,171 & .84 \\
YJMob-C & 12,722 & 11,242 & .88 \\
\bottomrule
\end{tabular}
\vspace{-4mm}
\end{table}

\subsection{Release-Level Privacy}
\label{app:privacy}

Table~\ref{tab:privacy_full} reports black-box training-membership inference using DOMIAS~\cite{vanbreugel2023domias}. The attacker observes only the released synthetic population and tests whether a candidate real trajectory belonged to the generator's training set. Under this  attack, all three regimes remain at chance level, indicating no detectable training-membership leakage under the black-box attack.

\begin{table}[]
\centering
\tiny
\caption{Black-box training membership inference at $n=10{,}000$; AUC $0.5$ indicates chance.}
\vspace{-4mm}
\label{tab:privacy_full}
\begin{tabular}{lccc}
\toprule
Release & Mean AUC $\rightarrow .5$ & Worst population & TPR@1\% FPR \\
\midrule
Full specification & .504 & .517 & .009 \\
Persistent-only & .503 & .520 & .010 \\
De-novo & .501 & .511 & .010 \\
\bottomrule
\end{tabular}
\end{table}

\section{Expanded Ablation Study}
\label{app:ablation}

Table~\ref{tab:ablation_full} consolidates the final ablation suite. Retrained interventions measure the effect of removing supervision, objectives, or architectural inputs, while decode-time interventions remove deterministic channels from the shipped checkpoint. Positive $\Delta$MAE indicates worse behavioral realization.

\begin{table*}[t]
\centering
\tiny
\setlength{\tabcolsep}{4pt}
\caption{\textbf{Expanded behavioral ablation study.}
The count-input study reports combined-35 MAE, which equals the All-35 MAE of Table~\ref{tab:rq1_main} except that daily factors are normalized by the SD of person-level ten-day averages rather than of single days, with $\Delta$MAE relative to its matched shipped arm (A0); all other blocks use the All-35 MAE of Table~\ref{tab:rq1_main}. Trajectory-progress ablations report MAE with $\Delta$MAE relative to their corresponding baselines $(.119/.167/.206)$ for Shanghai/Shenzhen/YJMob-B and additionally report the change in profile agreement. A0 and these baselines are the same three retrained seeds of the shipped configuration, scored with the two metrics; Table~\ref{tab:rq1_main} instead uses the main checkpoint. Remaining retrained and decode-time interventions report $\Delta$MAE directly. Retrained interventions use three seeds per arm. The second A3 row scores the same three runs with the All-35 MAE, relative to the baselines $(.119/.167/.206)$; these are the values used in Section~\ref{sec:ablation_results} and Table~\ref{tab:rq4_main}. All-35 rows use two generation draws per run, and combined-35 rows five.}
\vspace{-4mm}
\label{tab:ablation_full}
\begin{tabular}{llrrr}
\toprule
\textbf{Group} & \textbf{Intervention / metric} &
\textbf{Shanghai} & \textbf{Shenzhen} & \textbf{YJMob-B} \\
\midrule

\multirow{5}{*}{Count-input study}
& A0: shipped model & .134 & .180 & .232 \\
& A1: remove count from pointer key & .158 (+.024) & .228 (+.048) & .292 (+.060) \\
& A2: predicted count in training key & .159 (+.025) & .229 (+.049) & .277 (+.045) \\
& A3: remove count supervision  & .774 (+.640) & .866 (+.686) & .820 (+.588) \\
& A3, All-35 MAE (single-day normalization) & .713 (+.594) & .804 (+.637) & .766 (+.560) \\
\midrule

\multirow{2}{*}{Major retrained}
& Remove trajectory progress: MAE ($\Delta$) & .229 (+.1103) & .281 (+.1137) & .331 (+.1258) \\
& Remove trajectory progress: $\Delta$Profile  & -.0363 & -.0542 & -.0783 \\
\midrule

\multirow{6}{*}{Other retrained}
& Remove coordinate loss & -.0010 & -.0136 & +.0265 \\
& Remove coordinate-mixture objective & +.0162 & +.0156 & +.0273 \\
& Remove existence supervision & +.0099 & +.0576 & +.0009 \\
& Remove daily context from Place Layout Generator & -- & +.0093 & +.0064 \\
& Canonical $\rightarrow$ direct place layout & -- & +.0067 & +.0103 \\
& Remove direct decoder-home context & -- & +.0001 & +.0035 \\
\midrule

\multirow{6}{*}{Decode-time}
& Remove place-layout realization & +.0114 & +.0081 & +.0205 \\
& Remove work-slot existence & +.0024 & +.0127 & +.0005 \\
& Remove daily-state deficit & +.0003 & +.0011 & +.0010 \\
& Remove routine-count post-processing & +.0002 & +.0003 & +.0001 \\
& Remove novel-jump deficit & -.0009 & +.0008 & +.0126 \\
& Remove all five channels & +.0121 & +.0214 & +.0316 \\
\bottomrule
\end{tabular}
\vspace{-4mm}
\end{table*}

\textbf{Training-seed variance -}
Across three independently trained checkpoints per population, persistent-request MAE averages $0.221$ with training-seed SD $0.0025$, compared with generation-draw SD $0.0034$. Thus, the large retrained ablation effects reported below substantially exceed ordinary training variability.

\textbf{Trajectory progress -}
Retraining without trajectory-level progress increases MAE by $0.110$--$0.126$ SD and lowers profile agreement on all three populations (Table~\ref{tab:ablation_full}). A decode-time stress test, which replaces each person's progress with population-typical progress in the shipped checkpoint, produces a larger failure; because that input is out of distribution, we report the retrained ablation as the effect size.

\textbf{Recurrent-place count supervision and pointer input - }
Table~\ref{tab:ablation_full} separates the effect of recurrent-place count supervision from the train--generation count-input asymmetry. Removing the count from the pointer key (A1) increases MAE by $18$--$27\%$, while replacing the true training count with the Place Layout Generator's predicted count (A2) increases MAE by $19$--$27\%$.
Thus, matching the training and generation inputs does not improve performance. Removing count supervision altogether (A3) is substantially more damaging, increasing combined-35 MAE by $3.5$--$5.8\times$. This confirms that supervised recurrent-place usage is the primary mechanism, while the count channel provides a smaller additional benefit.

\textbf{Recurrent-place usage dominates behavioral realization - }
Removing visitation-count supervision produces by far the largest degradation, increasing All-35 MAE by $0.560$--$0.637$ SD (second A3 row of Table~\ref{tab:ablation_full}). The resulting checkpoints remain numerically active, but fail to use recurrent places with the intended frequencies, showing that plausible recurrent locations alone are insufficient.

\textbf{Other components refine rather than drive alignment -}
The coordinate-mixture objective, canonical spatial factorization, and daily layout context provide consistent but comparatively small gains. Existence supervision is particularly important on Shenzhen, whereas direct decoder-home context is negligible. The raw coordinate-loss effect is population dependent.

\textbf{Decode-time corrections are secondary -}
Among deterministic channels, layout realization contributes most consistently, while daily-state and routine-count corrections are negligible and work-slot and novel-jump effects are population dependent. Even removing all five channels together raises MAE by only $0.012$--$0.032$ SD, against $0.560$--$0.637$ SD for removing recurrent-place count supervision, so behavioral realization does not come from decode-time boosting of request-matching choices.

\section{City-Aware Grounding Intervention}
\label{app:grounding}
\label{app:grounding_intervention}

\begin{table*}[]
\centering
\tiny
\caption{ Zone-occupancy $R^2$ before $\rightarrow$ after final grounding. }
\vspace{-4mm}
\label{tab:grounding_r2}
\begin{tabular}{lccc}
\toprule
Population & Full & Persistent & De-novo \\
\midrule
Shanghai & .958$\rightarrow$.967 & .961$\rightarrow$.975 & .959$\rightarrow$.960 \\
Shenzhen & .954$\rightarrow$.969 & .959$\rightarrow$.968 & .940$\rightarrow$.953 \\
YJMob-A & .890$\rightarrow$.919 & .901$\rightarrow$.919 & .902$\rightarrow$.930 \\
YJMob-B & .814$\rightarrow$.838 & .820$\rightarrow$.852 & .829$\rightarrow$.867 \\
YJMob-C & .781$\rightarrow$.802 & .792$\rightarrow$.816 & .789$\rightarrow$.835 \\
\bottomrule
\end{tabular}
\vspace{-4mm}
\end{table*}

The final home-density and destination-attractiveness mechanisms are evaluated on the final 256-zone occupancy task rather than the retired busiest-cell formulation. Table~\ref{tab:grounding_r2} reports the before/after occupancy result for every population and release regime. Grounding improves aggregate occupancy on nearly every population/regime combination. The largest improvements occur on the YJMob populations and on Shenzhen. Next-visit performance changes negligibly, confirming that the intervention primarily changes where individuals are grounded rather than their local temporal dynamics.
The same intervention causes a small increase in behavioral MAE on some populations. It was therefore promoted for spatial fidelity and downstream population utility rather than as a behavioral-alignment mechanism. 
We additionally sweep the destination-attractiveness weight $\lambda$, distance scale $\tau$, and candidate-set size $K$ around their selected values on the validation split. Across all populations and one-at-a-time settings, persistent-request MAE varies by at most
$1.039\times$, while spatial density and coverage respond more strongly. Thus, grounding hyperparameters primarily affect population placement and are not responsible for the behavioral-alignment result.

\subsection{Removing the Destination Prior}
\label{app:grounding_prior}

At grounding, each generated place is assigned to one of the $K$ cells nearest its generated coordinate $q$, cell $c$ being chosen with probability proportional to $\exp(\lambda\,\mathrm{pop}_c-\lVert q-c\rVert/\tau)$, where $\mathrm{pop}_c$ is the centred log of the training population's person-hours in $c$. Setting $\lambda=0$ removes this destination prior and leaves distance-only grounding; nothing else in the decode configuration changes. We regenerate the de-novo release of Table~\ref{tab:benchmark_mega} on its own generation path with and without the prior, three draws each, score both identically, and report the paired change in Table~\ref{tab:grounding_prior}.

Removing the prior leaves behavior essentially unchanged: Feature KS, Realism, Dist.\ JS, and every task and behavior-preservation score in the table change by at most $0.01$, and the split of Feature KS between the 19 copula-supplied and the 16 generator-produced characteristics stays the same ($2.15\times$ and $1.91\times$ without the prior, $2.19\times$ and $1.90\times$ with it; Appendix~\ref{app:input_realized}). The prior acts on placement, as intended: without it, Cell JSD rises by $0.053$, OD JSD by $0.010$, and coverage by $0.37$, taking it above the real level of one, so the prior keeps the release from over-dispersing across the city.

\begin{table*}[]
\centering
\tiny
\caption{Change in the de-novo release when the destination prior is removed ($\lambda=0$ minus shipped $\lambda$), five-population means of three generation draws each.}
\vspace{-4mm}
\label{tab:grounding_prior}
\begin{tabular}{lccccccccccc}
\toprule
& Feat.\ KS & Realism & Dist.\ JS & Next Acc. & Occ.\ $R^2$ & Prefix F1 & Rec.\ NDCG & Act.\ F1 & Cell JSD & OD JSD & Coverage \\
\midrule
$\Delta$ & $-0.01$ & $0.00$ & $-0.002$ & $0.000$ & $-0.003$ & $-0.001$ & $0.000$ & $0.000$ & $+0.053$ & $+0.010$ & $+0.37$ \\
\bottomrule
\end{tabular}
\end{table*}

\section{Robustness Studies}
\label{app:robustness}
\subsection{Partial Persistent Specifications}

\begin{table}[]
\centering
\tiny
\caption{ Requested-profile agreement as progressively more persistent characteristics are supplied. }
\vspace{-4mm}
\label{tab:partial_specification}
\begin{tabular}{lrrrrr}
\toprule
$k$ supplied
& SH & SZ & YJ-A & YJ-B & YJ-C \\
\midrule
0  & .580 & .471 & .581 & .597 & .556 \\
2  & .660 & .607 & .776 & .764 & .781 \\
5  & .829 & .747 & .780 & .761 & .756 \\
10 & .932 & .788 & .784 & .889 & .887 \\
19 & .949 & .921 & .935 & .917 & .928 \\
\bottomrule
\end{tabular}
\end{table}

When only part of the persistent vector is supplied, remaining values are conditionally imputed from the training population. Table~\ref{tab:partial_specification} shows how profile agreement changes as the caller supplies progressively more persistent characteristics. This shows that useful behavioral guidance emerges before the full 19-dimensional persistent request is supplied,
although the amount of information required differs substantially across populations. The experiment measures partial-request generation rather than inference of unknown characteristics, because unspecified values are imputed.
\subsection{Temporal Resolution}

\begin{table}[]
\centering
\tiny
\caption{ Hourly versus native half-hour YJMob generation. }
\vspace{-4mm}
\label{tab:temporal_resolution}
\begin{tabular}{lcc}
\toprule
Population & Profile: 24$\rightarrow$48 & Full-spec MAE: 24$\rightarrow$48 \\
\midrule
YJMob-A & .935$\rightarrow$.949 & .149$\rightarrow$.275 \\
YJMob-B & .917$\rightarrow$.921 & .173$\rightarrow$.286 \\
YJMob-C & .928$\rightarrow$.915 & .160$\rightarrow$.276 \\
\bottomrule
\end{tabular}
\end{table}

YJMob is natively observed at 30-minute resolution. Table~\ref{tab:temporal_resolution} compares the default 24-slot hourly representation with its native 48-slot representation. This  shows that the finer temporal grid provides no consistent profile improvement and substantially increases fine-grained behavioral error on all three populations. This supports the hourly representation used by the main experiments.

\begin{table}[]
\centering
\tiny
\caption{ Ten-day versus fifteen-day generation. }
\vspace{-4mm}
\label{tab:window_length}
\begin{tabular}{lcc}
\toprule
Population
& Profile: 10d$\rightarrow$15d
& Full-spec MAE: 10d$\rightarrow$15d \\
\midrule
Shenzhen & .921$\rightarrow$.911 & .122$\rightarrow$.144 \\
YJMob-A & .935$\rightarrow$.933 & .149$\rightarrow$.148 \\
YJMob-B & .917$\rightarrow$.902 & .173$\rightarrow$.162 \\
YJMob-C & .928$\rightarrow$.928 & .160$\rightarrow$.149 \\
\bottomrule
\end{tabular}
\end{table}

\subsection{Observation Window}

Table~\ref{tab:window_length} tests whether the main conclusions depend on the ten-day observation horizon by extending generation to fifteen days. The longer observation window produces only modest and inconsistent changes. YJMob-A/B/C change little in behavioral error, while the sparse Shenzhen population degrades somewhat. The main conclusions therefore do not depend on a particularly favorable ten-day horizon.

\subsection{Scenario Transfer}
\label{app:scenario_transfer}
We evaluate whether a model trained on YJMob-B business-as-usual mobility can realize YJMob-C emergency-period requests without retraining. Source and target users are disjoint for this evaluation. Table~\ref{tab:scenario_transfer} shows that the transferred model remains close to the matched YJMob-C model across behavioral, sequence, spatial, and downstream measures. In particular, normalized
feature KS is $1.518$ versus $1.560$ in-domain, while the generated profile distribution is within TV $0.011$ of real YJMob-C.

\begin{table}[]
\centering
\tiny
\setlength{\tabcolsep}{4pt}
\caption{
All methods are evaluated against real YJMob-C mobility. The transfer arm uses YJMob-C requests from users disjoint from YJMob-B training. Lower is better for KS, realism, JSD, profile TV, and SIR MAPE; higher is better for Acc@1 and $R^2$.}
\vspace{-4mm}
\label{tab:scenario_transfer}
\begin{tabular}{lcccccccc}
\toprule
\textbf{Setting} & \textbf{Feat. KS} & \textbf{Realism} & \textbf{Cell JSD} & \textbf{OD JSD} & \textbf{Profile TV} & \textbf{Next Acc.} & \textbf{Occ. $R^2$} & \textbf{SIR MAPE} \\
\midrule
Real YJMob-C reference & .840 & .713 & .3859 & .1357 & .0304 & .5247 & .8678 & 24.2\% \\
YJMob-C model & 1.560 & 1.018 & .4513 & .1764 & .0324 & .5235 & .8430 & 32.1\% \\
YJMob-B $\rightarrow$ YJMob-C & 1.518 & 1.068 & .4513 & .1750 & \textbf{.0106} & .5228 & .8509 & 38.5\% \\
\bottomrule
\end{tabular}
\vspace{-4mm}
\end{table}

Table~\ref{tab:transfer_components} lists where each part of the transfer row comes from. Every generation-side component is YJMob-B's, and nothing on the generation side is recomputed from YJMob-C: YJMob-C supplies only the requests, the 19 persistent characteristics of 1,000 of its test users who are absent from YJMob-B's training split, and everything used for scoring. No daily intentions are requested, as in the in-domain row, so day-level behavior comes from the YJMob-B model. Generated records on the $2.05\%$ of cells absent from YJMob-C's grid are mapped to the nearest YJMob-C cell.

\begin{table}[]
\centering
\tiny
\caption{Source of every component in the YJMob-B$\rightarrow$YJMob-C transfer of Table~\ref{tab:scenario_transfer}.}
\vspace{-4mm}
\label{tab:transfer_components}
\begin{tabular}{p{6.4cm}p{4.6cm}}
\toprule
Component & Taken from \\
\midrule
Trained weights: encoder, Place Layout Generator, Multi-Day Planner, trajectory decoder, novel-location head & YJMob-B \\
Population statistics that standardize requests and layouts & YJMob-B training split \\
Decode and grounding configuration & YJMob-B \\
Home Location Model, its home pool, and its bandwidth & YJMob-B \\
Destination prior (training person-hours per cell) & YJMob-B \\
Cell vocabulary and grid & YJMob-B \\
Calendar carriers (day-of-week rows only) & YJMob-B training people \\
Requests: 19 persistent characteristics & YJMob-C: 1,000 test users absent from YJMob-B's training split \\
Scoring: real references, nulls, profile scorer, zones, SIR rate, and task test sets & YJMob-C \\
\bottomrule
\end{tabular}
\end{table}

\subsection{Cross-City Transfer (Preliminary)}
\label{app:cross_city}
Scenario transfer (Appendix~\ref{app:scenario_transfer}) stays within one region. To probe which parts of \solution{} carry across cities, we combine the behavioral core trained on Shanghai, that is, every trained network except the Home Location Model, with Shenzhen's city-level components: its Home Location Model and home pool, destination prior, normalization statistics, and cell grid. Both cities use a 200\,m grid and 48 recurrent slots (Table~\ref{tab:dataset_full}), which makes them the cleanest pair. The combined model places people in Shenzhen as well as Shenzhen's own model (cell JSD $0.077$ against $0.079$), so the city-level components carry the geography of the target city. As for every baseline, the behavioral core itself is trained on each city's own trajectories, which takes 20 minutes to 2 hours on one GPU for our populations; a core that transfers across cities, whose mobility patterns and urban environments differ widely, is left to future work.

\section{The Released Synthetic Dataset}
\label{app:release}

This appendix documents the released synthetic dataset: its composition, how it was generated and curated, its quality against held-out real people, its scores under the common benchmark protocol, and its utility on two standard downstream tasks. Unless stated otherwise, every number compares the release with the real locked-test people, who took no part in training the generator or in building the release.

\subsection{Composition and Format}

The release contains 1.16 million synthetic people and 143 million hourly records across the five populations (Table~\ref{tab:release_composition}). Every person covers ten days at one-hour resolution. Hours without a record are stored as missing, and synthetic people are observed at 46--75\% of their hours, as the real populations are. The two large populations (Shanghai, YJMob-A) are released at about twice their real size and the three smaller ones at 300,000 people each, 17--24$\times$ their real size. Each population is split into one file per exploration--return profile (Routiner, Regular, Scouter) in the real population's proportions, and every released person scores as the profile of their file under the population's profile scorer. Each file is a compressed NumPy archive holding, per person, the occupied cell and semantic state of every hour, the weekday of every day, the home cell, and the 19 persistent characteristics measured on the released trace, together with the city's cell table and the generation metadata. No real records, split lists, or trained checkpoints are distributed.

\begin{table}[]
\centering
\tiny
\setlength{\tabcolsep}{3pt}
\caption{Composition of the released synthetic dataset. ``$\times$ real'' compares the number of synthetic people with the full real population (all splits).}
\vspace{-4mm}
\label{tab:release_composition}
\begin{tabular}{lrrrrrrr}
\toprule
Population & Routiner & Regular & Scouter & Synthetic people & Records & Real people & $\times$ real \\
\midrule
Shanghai & 21,000 & 70,000 & 29,000 & 120,000 & 21.6\,M & 58,473 & 2.1 \\
Shenzhen & 133,000 & 141,000 & 26,000 & 300,000 & 34.8\,M & 12,738 & 23.6 \\
YJMob-A & 30,000 & 80,000 & 30,000 & 140,000 & 16.2\,M & 68,044 & 2.1 \\
YJMob-B & 50,000 & 172,000 & 78,000 & 300,000 & 37.0\,M & 18,004 & 16.7 \\
YJMob-C & 57,000 & 168,000 & 75,000 & 300,000 & 33.1\,M & 16,892 & 17.8 \\
\midrule
Total & 291,000 & 631,000 & 238,000 & 1,160,000 & 142.7\,M & 174,151 & 6.7 \\
\bottomrule
\end{tabular}
\end{table}

\subsection{Construction}

The release is built in five steps, using real people of the training split only.
(i)~\emph{Draw}: for each profile, de-novo requests are sampled from a Gaussian copula fitted to the 19 persistent characteristics of the real training people of that profile, so no real individual's description is used.
(ii)~\emph{Generate}: each person is generated by the de-novo path of \solution{} and grounded on every cell of the city observed in the raw feed outside the validation and test people's records, rather than only on the cells visited by the kept real people, as in the benchmark of Section~\ref{sec:population_quality}.
(iii)~\emph{Verify}: every candidate is measured with the same labelling and feature code as the real data and is kept only if it has records on all ten days, a record count within the real training range, and all 19 characteristics within the real training range, and if it scores as the requested profile.
(iv)~\emph{Curate}: discriminator rejection sampling~\cite{azadi2019drs} re-weights the candidates towards the real population. A gradient-boosted classifier separates the real training people of the profile from the candidates on their 19 measured characteristics and record count, and each candidate is kept with probability $\min(1, r/M)$, where $r$ is the estimated density ratio $p_{\mathrm{real}}/p_{\mathrm{syn}}$ and $M$ its 95th percentile.
(v)~\emph{Release}: the target number of people per profile is drawn at random from the survivors.
Table~\ref{tab:release_construction} reports each step. Between 54\% and 91\% of the drawn candidates of a profile pass verification, every released person scores as the profile of their file, and curation lowers the mean factor KS against held-out real people by 6--42\% while leaving it above the real-versus-real level.

\begin{table*}[]
\centering
\tiny
\caption{Construction of the release. ``Passed'' counts candidates that pass verification; ``Profile'' is the share of released people who score as the profile of their file. Factor KS is the mean KS distance over the 19 persistent characteristics against held-out real people of the profile, before and after curation, with the real-versus-real value in parentheses.}
\vspace{-4mm}
\label{tab:release_construction}
\begin{tabular}{llrrrcc}
\toprule
Population & Profile & Drawn & Passed & Released & Profile & Factor KS: before / after (real--real) \\
\midrule
Shanghai & Routiner & 227,328 & 130,135 & 21,000 & 100\% & 0.149 / 0.086 (0.020) \\
 & Regular & 491,520 & 427,608 & 70,000 & 100\% & 0.068 / 0.053 (0.012) \\
 & Scouter & 215,040 & 183,830 & 29,000 & 100\% & 0.079 / 0.063 (0.016) \\
Shenzhen & Routiner & 1,480,704 & 802,962 & 133,000 & 100\% & 0.118 / 0.083 (0.031) \\
 & Regular & 940,032 & 849,180 & 141,000 & 100\% & 0.111 / 0.077 (0.035) \\
 & Scouter & 184,320 & 156,596 & 26,000 & 100\% & 0.172 / 0.128 (0.088) \\
YJMob-A & Routiner & 221,184 & 182,987 & 30,000 & 100\% & 0.120 / 0.113 (0.021) \\
 & Regular & 577,536 & 479,507 & 80,000 & 100\% & 0.102 / 0.083 (0.014) \\
 & Scouter & 251,904 & 225,125 & 30,000 & 100\% & 0.104 / 0.075 (0.019) \\
YJMob-B & Routiner & 405,504 & 299,514 & 50,000 & 100\% & 0.148 / 0.123 (0.034) \\
 & Regular & 1,216,512 & 1,039,869 & 172,000 & 100\% & 0.111 / 0.094 (0.021) \\
 & Scouter & 516,096 & 470,819 & 78,000 & 100\% & 0.124 / 0.093 (0.033) \\
YJMob-C & Routiner & 460,800 & 346,669 & 57,000 & 100\% & 0.139 / 0.117 (0.040) \\
 & Regular & 1,247,232 & 1,007,837 & 168,000 & 100\% & 0.111 / 0.095 (0.020) \\
 & Scouter & 516,096 & 454,711 & 75,000 & 100\% & 0.121 / 0.095 (0.034) \\
\bottomrule
\end{tabular}
\end{table*}

\subsection{Quality Against Held-Out Real People}

Table~\ref{tab:release_quality} compares each population's release with its real locked-test people; in parentheses, the same number for the real training people, two samples of one real population and the best a generator can reach. Factor KS is the mean KS distance over the 19 persistent characteristics, and mobility JSD is the mean Jensen--Shannon divergence over seven classic mobility distributions, reported individually in Table~\ref{tab:release_distributions}. Cells visited is the share of the city's cells that the release and the whole real population reach. Precision, recall, density, and coverage~\cite{kynkaanniemi2019prdc,naeem2020prdc} are computed in the standardized 19-characteristic space with $k=5$. Because curation acts on the 19 characteristics, factor KS and the four nearest-neighbour scores partly reflect curation, so we treat the downstream tasks below, which curation never sees, as the main evidence of quality. Because the release is grounded on every cell of the raw feed, it reaches 97.5--100\% of the city's cells, whereas the kept real people reach 81--100\%.

\begin{table*}[]
\centering
\tiny
\caption{Quality of the release against the real locked-test people; real training people in parentheses.}
\vspace{-4mm}
\label{tab:release_quality}
\begin{tabular}{lccccccc}
\toprule
Population & Factor KS $\downarrow$ & Mobility JSD $\downarrow$ & Cells visited: syn.\ / real & Precision & Recall & Density & Coverage \\
\midrule
Shanghai & 0.029 (0.008) & 0.0104 (0.0058) & 99.6\% / 100.0\% & 0.93 (0.96) & 0.95 (0.95) & 0.58 (0.64) & 0.94 (0.97) \\
Shenzhen & 0.039 (0.018) & 0.0062 (0.0032) & 100.0\% / 93.5\% & 0.94 (0.96) & 0.95 (0.96) & 0.62 (0.67) & 0.95 (0.97) \\
YJMob-A & 0.045 (0.008) & 0.0142 (0.0060) & 97.5\% / 81.3\% & 0.91 (0.94) & 0.92 (0.94) & 0.53 (0.59) & 0.93 (0.97) \\
YJMob-B & 0.056 (0.014) & 0.0233 (0.0155) & 99.9\% / 81.3\% & 0.92 (0.95) & 0.91 (0.95) & 0.54 (0.61) & 0.92 (0.97) \\
YJMob-C & 0.054 (0.018) & 0.0245 (0.0181) & 100.0\% / 81.5\% & 0.92 (0.95) & 0.91 (0.94) & 0.54 (0.60) & 0.93 (0.97) \\
\bottomrule
\end{tabular}
\end{table*}

\begin{table*}[]
\centering
\tiny
\caption{Jensen--Shannon divergence of the release from the real locked-test people on seven mobility distributions; real training people in parentheses.}
\vspace{-4mm}
\label{tab:release_distributions}
\begin{tabular}{lccccccc}
\toprule
Population & Jump length & Radius of gyration & Distinct places & Stay duration & Daily places & Hourly activity & Cell popularity \\
\midrule
Shanghai & 0.0089 (0.0002) & 0.0021 (0.0008) & 0.0013 (0.0008) & 0.0006 (0.0000) & 0.0004 (0.0000) & 0.0000 (0.0000) & 0.0596 (0.0387) \\
Shenzhen & 0.0036 (0.0014) & 0.0051 (0.0045) & 0.0022 (0.0015) & 0.0010 (0.0002) & 0.0011 (0.0001) & 0.0004 (0.0000) & 0.0304 (0.0143) \\
YJMob-A & 0.0112 (0.0000) & 0.0071 (0.0011) & 0.0027 (0.0022) & 0.0001 (0.0000) & 0.0007 (0.0001) & 0.0004 (0.0000) & 0.0772 (0.0388) \\
YJMob-B & 0.0169 (0.0001) & 0.0081 (0.0022) & 0.0062 (0.0053) & 0.0003 (0.0000) & 0.0006 (0.0002) & 0.0002 (0.0000) & 0.1309 (0.1007) \\
YJMob-C & 0.0172 (0.0001) & 0.0084 (0.0023) & 0.0086 (0.0082) & 0.0002 (0.0000) & 0.0004 (0.0001) & 0.0003 (0.0000) & 0.1367 (0.1161) \\
\bottomrule
\end{tabular}
\end{table*}

\subsection{Scores Under the Benchmark Protocol}
\label{app:release_benchmark}

To compare the released files directly with the de-novo row of Table~\ref{tab:benchmark_mega}, we score them with the benchmark's own code and real references. For each population, five random subsamples of 1,000 people are drawn across the three profile files in the release's proportions, each person keeping the calendar of their file. Because the release is grounded on the full city, some of its records fall on cells that no kept real person visits (none on Shanghai, 0.1\% on Shenzhen, 1.6--2.5\% on YJMob); these cells are added to the benchmark's vocabulary so that the records are scored rather than dropped, which leaves every other arm unchanged.

Table~\ref{tab:release_bench_mean} reports the five-population means. The released files are closer to real people than the de-novo row on behavioral fidelity, distributional fidelity, and sequence realism, and on par or better on every task and behavior-preservation column; Table~\ref{tab:release_bench_pop} shows that the lead in Feature KS and Realism holds on every population. Curation uses the 19 characteristics of real training people, so we also score Feature KS against held-out test people, whom curation never sees: the release moves from $1.54\times$ to $1.60\times$, about as much as the de-novo row ($2.05\times$ to $2.09\times$). Membership inference on the released files, run with DOMIAS at $n=10{,}000$ exactly as in Table~\ref{tab:privacy_full}, gives results similar to its de-novo row: mean AUC $0.5026$, worst population $0.5145$, and TPR $0.0112$ at 1\% FPR, all at the level of random guessing.

Per profile, each file is scored against real people of the same profile, with the floor rebuilt from same-profile training people (Table~\ref{tab:release_bench_profile}). Under the benchmark's frozen profile clustering, $97.4$--$100\%$ of each file's people are classified as the file's profile. On next-visit prediction, profile prediction from prefixes, and activity states, models trained on a profile file come within $0.01$ of models trained on the same number of real people of that profile.


\begin{table*}[t]
\centering
\tiny
\setlength{\tabcolsep}{2.5pt}
\renewcommand{\arraystretch}{1.15}
\caption{The released files scored under the benchmark protocol, on the behavioral, distributional, realism, task, and behavior-preservation columns of Table~\ref{tab:benchmark_mega}; five-population means. The release row averages five random subsamples of 1,000 people per population. Feature KS is given against the train cohort, as in Table~\ref{tab:benchmark_mega}, and against held-out test people.}
\vspace{-4mm}
\label{tab:release_bench_mean}
\begin{tabular}{lcccccccccc}
\toprule
Arm &
\makecell{Feat. KS\\(train) $\downarrow$} &
\makecell{Feat. KS\\(test) $\downarrow$} &
\makecell{Dist.\\JS $\downarrow$} &
\makecell{Realism\\$\downarrow$} &
\makecell{Next\\Acc. $\uparrow$} &
\makecell{Occ.\\$R^2$ $\uparrow$} &
\makecell{SIR\\MAPE $\downarrow$} &
\makecell{Prefix\\F1 $\uparrow$} &
\makecell{Rec.\\NDCG $\uparrow$} &
\makecell{Act.\\F1 $\uparrow$} \\
\midrule
Real reference &
\textit{1.00} & -- & \textit{.078} &
\textit{.90} & \textit{.548} & \textit{.929} &
\textit{12.1} & \textit{.715} & \textit{.900} &
\textit{.441} \\

\solution{}, de-novo row &
2.05 & 2.09 & .107 & 1.42 & .542 &
\textbf{.909} & 21.1 & .696 & .895 & .450 \\

Released files &
\textbf{1.54} & \textbf{1.60} &
\textbf{.094} & \textbf{1.20} &
\textbf{.545} & .908 & \textbf{19.2} &
\textbf{.711} & \textbf{.899} &
\textbf{.451} \\
\bottomrule
\end{tabular}
\end{table*}

\begin{table}[]
\centering
\tiny
\caption{Feature KS against the train cohort and against held-out test people, and Realism, per population: the de-novo row of Table~\ref{tab:benchmark_mega} (three draws) and the released files (five subsamples).}
\vspace{-4mm}
\label{tab:release_bench_pop}
\begin{tabular}{lcccccc}
\toprule
& \multicolumn{3}{c}{De-novo row} & \multicolumn{3}{c}{Released files} \\
\cmidrule(lr){2-4}\cmidrule(lr){5-7}
Population & KS train & KS test & Realism & KS train & KS test & Realism \\
\midrule
Shanghai & 2.13 & 2.05 & 2.09 & \textbf{1.45} & \textbf{1.48} & \textbf{1.82} \\
Shenzhen & 2.82 & 2.95 & 1.29 & \textbf{1.63} & \textbf{1.67} & \textbf{1.02} \\
YJMob-A & 1.66 & 1.79 & 1.13 & \textbf{1.40} & \textbf{1.54} & \textbf{0.99} \\
YJMob-B & 1.84 & 1.89 & 1.30 & \textbf{1.76} & \textbf{1.66} & \textbf{1.12} \\
YJMob-C & 1.82 & 1.78 & 1.27 & \textbf{1.46} & \textbf{1.64} & \textbf{1.04} \\
\midrule
Mean & 2.05 & 2.09 & 1.42 & \textbf{1.54} & \textbf{1.60} & \textbf{1.20} \\
\bottomrule
\end{tabular}
\end{table}

\begin{table*}[]
\centering
\tiny
\caption{The release per profile, scored against real people of the same profile with a same-profile floor: Feature KS against the train cohort / against held-out test people / Realism, for real validation people of the profile and for the profile file (mean of five subsamples), and the share of the file's people classified as its profile. $n$ is the matched sample size.}
\vspace{-4mm}
\label{tab:release_bench_profile}
\begin{tabular}{llrccc}
\toprule
Profile & Population & $n$ & Real people of the profile & Profile file & In-profile share \\
\midrule
Routiner & Shanghai & 1,000 & 0.73 / 0.83 / 0.61 & 1.52 / 1.76 / 1.06 & .999 \\
 & Shenzhen & 1,000 & 0.67 / 1.31 / 0.47 & 2.39 / 1.69 / 1.01 & .995 \\
 & YJMob-A & 1,000 & 0.89 / 0.90 / 0.77 & 1.93 / 2.06 / 1.56 & .996 \\
 & YJMob-B & 1,000 & 1.22 / 1.32 / 0.90 & 1.86 / 2.19 / 1.72 & 1.000 \\
 & YJMob-C & 1,000 & 1.16 / 1.16 / 0.75 & 1.76 / 2.17 / 1.76 & .974 \\
\midrule
Regular & Shanghai & 1,000 & 1.29 / 0.97 / 0.91 & 1.53 / 1.70 / 1.28 & 1.000 \\
 & Shenzhen & 1,000 & 1.55 / 1.10 / 0.76 & 2.46 / 2.01 / 1.28 & 1.000 \\
 & YJMob-A & 1,000 & 0.95 / 0.85 / 0.69 & 1.72 / 1.63 / 1.11 & .997 \\
 & YJMob-B & 1,000 & 0.95 / 1.14 / 0.64 & 1.66 / 1.69 / 1.05 & 1.000 \\
 & YJMob-C & 1,000 & 0.94 / 0.89 / 0.68 & 1.86 / 1.78 / 1.07 & .992 \\
\midrule
Scouter & Shanghai & 1,000 & 0.87 / 0.84 / 0.58 & 1.42 / 1.84 / 1.07 & .999 \\
 & Shenzhen & 386 & 1.10 / 1.24 / 0.80 & 1.58 / 1.92 / 1.18 & .994 \\
 & YJMob-A & 1,000 & 1.03 / 0.86 / 0.71 & 1.74 / 1.91 / 0.89 & 1.000 \\
 & YJMob-B & 1,000 & 0.97 / 1.10 / 0.64 & 1.90 / 2.04 / 0.94 & 1.000 \\
 & YJMob-C & 1,000 & 1.15 / 1.32 / 0.76 & 1.84 / 2.10 / 0.86 & 1.000 \\
\bottomrule
\end{tabular}
\end{table*}

\subsection{Downstream Tasks at Release Scale}

We evaluate two of the most widely used tasks on real mobility data~\cite{luca2021mobilitysurvey}, one at the level of an individual and one at the level of a city. The same model is trained on all real training people, on the whole release, or on both, and is always tested on the real locked-test people; model selection never uses test people. This protocol complements the common benchmark of Appendix~\ref{app:utility} by design. The benchmark compares generators on equal terms: each downstream model is trained on 1,000 people per method, next-visit prediction is scored over a person-relative vocabulary, and results are averaged over the five populations. Here, models are trained on the full release, as a user of the dataset would train them, and are scored per population on standard city-level targets. The two protocols differ in task, training size, and aggregation, so their accuracies are not directly comparable.

\textbf{Next-location prediction -}
In the style of DeepMove~\cite{feng2018deepmove}, a causal Transformer (two layers, width 128) with a pointer over the person's earlier records and their visit and transition counts predicts the location a person occupies at their next observed hour, from the records so far (location, hour, weekday) and the hour of the next record. Locations are city cells on Shanghai and Shenzhen and 2\,km regions on YJMob, whose 500\,m cells jitter between neighbours. Each model trains for 20,000 steps and keeps its best checkpoint on 5\% of its own training people; it is tested on every observed hour of the last three days of each real test person, with one seed per arm.

\textbf{Crowd-flow prediction -}
In the style of ST-ResNet~\cite{zhang2017stresnet}, a convolutional network with four residual units and 64 channels predicts next hour's inflow and outflow of every 2\,km $\times$ 2\,km region, per 1,000 people, from the flows of the last three hours and of the same hour on the previous day, together with hour and weekday. Each training corpus is cut into 64 random sub-populations of the test population's size, so the model sees the sampling noise it faces at test time. Training stops when the error on sub-populations drawn from 10\% of the training people, held out, has not improved for 10 epochs. The model is tested on every region-hour of the real test population from hour 24 to 239, and we report $R^2$, computed once over all test region-hours and both flow directions, as mean $\pm$ SD over three seeds.

Table~\ref{tab:release_downstream} reports both tasks. Trained only on synthetic people, the next-location model reaches $100$--$101\%$ of the Acc@1 and $101$--$102\%$ of the Acc@5 of the same model trained on all real training people, and adding the release to the real people gives the best Acc@1 on every population. Because the release is $3$--$34\times$ larger than the real training split, Table~\ref{tab:release_scaling} separates the effect of size on Shenzhen. At equal size the synthetic corpus already matches the real one ($0.866$ vs.\ $0.862$ Acc@1), and accuracy rises with more synthetic people, to $0.872$ at 300,000. Real data benefits from size in the same way ($0.856$ with 4,000 people against $0.862$ with 8,917), but the real corpus cannot grow beyond its training split, whereas the release can be generated at any size. City-level flows are harder for synthetic data: crowd-flow models trained on the release reach an $R^2$ $0.011$--$0.054$ below models trained on real people, and adding the release to the real people does not improve on real data alone. The per-profile files also serve targeted augmentation: on the benchmark's next-visit task, synthetic people drawn for a population's rarest profile recover $83\%$ of the gain from adding real people of that profile (Appendix~\ref{app:utility}).

\begin{table*}[]
\centering
\tiny
\caption{Downstream tasks at release scale, tested on the real locked-test people. Next-location: one seed per arm. Crowd flow: $R^2$ over all test region-hours and both flow directions, mean $\pm$ SD over three seeds.}
\vspace{-4mm}
\label{tab:release_downstream}
\begin{tabular}{llrcccc}
\toprule
& & & \multicolumn{3}{c}{Next-location prediction} & Crowd flow \\
\cmidrule(lr){4-6}\cmidrule(lr){7-7}
Population & Trained on & People & Acc@1 $\uparrow$ & Acc@5 $\uparrow$ & Acc@10 $\uparrow$ & $R^2$ $\uparrow$ \\
\midrule
Shanghai & real & 40,934 & .808 & .928 & .941 & .911$\pm$.002 \\
 & synthetic & 120,000 & .809 & .942 & .954 & .857$\pm$.001 \\
 & real + synthetic & 160,934 & .816 & .947 & .960 & .886$\pm$.001 \\
\midrule
Shenzhen & real & 8,917 & .862 & .966 & .974 & .895$\pm$.002 \\
 & synthetic & 300,000 & .872 & .974 & .985 & .879$\pm$.000 \\
 & real + synthetic & 308,917 & .873 & .974 & .985 & .879$\pm$.001 \\
\midrule
YJMob-A & real & 47,631 & .533 & .809 & .874 & .798$\pm$.000 \\
 & synthetic & 140,000 & .540 & .815 & .881 & .744$\pm$.001 \\
 & real + synthetic & 187,631 & .547 & .811 & .887 & .776$\pm$.001 \\
\midrule
YJMob-B & real & 12,602 & .492 & .766 & .835 & .564$\pm$.002 \\
 & synthetic & 300,000 & .492 & .771 & .843 & .550$\pm$.001 \\
 & real + synthetic & 312,602 & .496 & .773 & .844 & .552$\pm$.001 \\
\midrule
YJMob-C & real & 11,824 & .486 & .761 & .829 & .499$\pm$.001 \\
 & synthetic & 300,000 & .492 & .766 & .838 & .488$\pm$.001 \\
 & real + synthetic & 311,824 & .493 & .766 & .838 & .491$\pm$.000 \\
\bottomrule
\end{tabular}
\end{table*}

\begin{table}[]
\centering
\tiny
\caption{Next-location prediction on Shenzhen with a growing number of training people (one seed each), tested on the real locked-test people.}
\vspace{-4mm}
\label{tab:release_scaling}
\begin{tabular}{lrccc}
\toprule
Trained on & People & Acc@1 $\uparrow$ & Acc@5 $\uparrow$ & Acc@10 $\uparrow$ \\
\midrule
real & 4,000 & .856 & .962 & .970 \\
real & 8,917 & .862 & .966 & .974 \\
synthetic & 8,917 & .866 & .971 & .981 \\
synthetic & 30,000 & .866 & .972 & .983 \\
synthetic & 100,000 & .870 & .973 & .985 \\
synthetic & 300,000 & .872 & .974 & .985 \\
\bottomrule
\end{tabular}
\end{table}

\subsection{Relation to the Benchmark and Intended Use}

The release differs from the de-novo generations of the cross-method benchmark (Section~\ref{sec:population_quality}) in four ways: each profile has its own copula, people are grounded on the full city rather than on the cells visited by the kept real people, every person passes verification, and the population is curated towards the real training people. Scored under the common protocol (Appendix~\ref{app:release_benchmark}), the released files are closer to real people than the de-novo row of Table~\ref{tab:benchmark_mega}; the full-scale tasks above follow a different protocol, and their accuracies are not comparable with that table. The release is intended for developing and benchmarking mobility-prediction and urban-analytics methods; its people correspond to no real individual and should not be used to draw conclusions about specific real people. With the released code, \solution{} can be retrained on the public populations and their part of the dataset regenerated at another temporal resolution or observation window, or in larger quantities, with the same verification and curation.